# SKIP-BO: Structural knowledge-informed priors with a kernel ensemble for constrained Bayesian optimization

Jongwon Park[1], Inhyo Lee[1], Junseo Park[1], Sukheon Kang[1] and Seunghwa Ryu[1,2,3] *

**Affiliations**

[1]Department of Mechanical Engineering, Korea Advanced Institute of Science and Technology (KAIST), 291 Daehak-ro, Yuseong-gu, Daejeon 34141, Republic of Korea

[2]KAIST InnoCORE PRISM-AI Center, Korea Advanced Institute of Science and Technology (KAIST), Daejeon, 34141, Republic of Korea

[3]Department of AX, Korea Advanced Institute of Science and Technology (KAIST), 291 Daehak-ro, Yuseong-gu, Daejeon 34141, Republic of Korea

*Corresponding author: ryush@kaist.ac.kr

# Abstract

Bayesian optimization (BO) is attractive for costly structural design, where only tens of analyses are affordable and the first iterations largely determine the practical cost. However, at this data-scarce stage, a suitable Gaussian process (GP) kernel is difficult to select in advance, and maximum likelihood length-scale estimates are unstable. Generic length-scale priors carry no structural information, whereas manual prior elicitation demands time and statistical expertise. This study aims to improve early search efficiency using structural knowledge available before analysis. We propose SKIP-BO, a constrained BO framework combining an ensemble (TRIO) averaging acquisition functions of three Matérn kernels with maximum a posteriori estimation using design-variable-specific length-scale priors elicited by a large language model (LLM) from structural-mechanics knowledge and frozen before optimization. SKIP-BO was evaluated on a 25-bar space truss and auxetic slit tubes. With priors on the objective GP only, the lower-risk setting, the five-iteration mean gap to the reference design decreased from 9.23% to 7.70% for the truss and from 33.68% to 14.81% for the tubes relative to TRIO without priors. It was also lower than that of the post hoc best single kernel and comparable at the final iteration, which TRIO alone did not consistently achieve. Magnitude-matched and axis-permuted priors, and fully Bayesian marginalization (truss only), did not reproduce the full early gain, suggesting that the priors provide both an appropriate length-scale magnitude and the relative ordering of design variables. These findings indicate that mechanics knowledge, elicited once by an LLM, can reduce costly analyses in structural design.

# 1. Introduction

Structural design requires evaluating responses such as stiffness and safety through repeated structural analyses. When these analyses rely on costly finite element (FE) models, surrogate models are often introduced to reduce the computational cost. However, an accurate surrogate itself requires a large training dataset, so surrogate-based optimization still demands many FE analyses [1]. For example, a deep neural network (DNN)-based design of slit-patterned tubes used more than 1,000 initial analyses per pattern and about 110 additional analyses per iteration [2].

Bayesian optimization (BO) is a sample-efficient method that sequentially selects the next analysis point using the predictions of a Gaussian process (GP) and an acquisition function [3–5], while constraints that can be evaluated only after an analysis can be handled with separate GPs [6,7]. BO has been applied to the robust design of steel frames, multi-objective structural design, and bridge girder design, among others [8–13]. However, when the analysis budget is limited to a few tens of evaluations, the number of analyses needed to reach a design of target quality dominates the practical cost, and this number depends strongly on the search efficiency of the first 5–10 iterations, when the GP is trained on the least data.

The sensitivity of GP-based BO in the small-data regime arises at two levels. First, depending on the smoothness order of the kernel and on whether isotropic or automatic relevance determination (ARD) length-scales are used, the predictions and acquisition function differ even on the same data, and the best kernel differs from problem to problem [14–16]. Second, ARD length-scales are most commonly obtained by maximum likelihood estimation (MLE), but the estimates from early data tend to be unstable or to drift to the bounds of the search range [17,18]. Two problems therefore coexist: the kernel is difficult to select in advance, and the length-scales within the selected kernel are difficult to trust.

Combining multiple kernels or surrogate models has been studied as a way to reduce dependence on a particular kernel choice [19–25]; in particular, an ensemble of Gaussian, Matérn-3/2, and Matérn-5/2 kernels improved the robustness of efficient global optimization (EGO) [15]. However, because each GP in an ensemble still estimates its length-scales from the same small dataset, the ensemble only spreads the risk of kernel-form selection and does not resolve the hyperparameter estimation problem within its members.

Maximum a posteriori (MAP) estimation with priors on the length-scales and fully Bayesian marginalization of the hyperparameters mitigate this estimation instability [14,26,27], but the generic priors used in these approaches do not reflect information on the structural geometry or load paths. Yet substantial structural information is available before any analysis, and physics-informed GPs have improved BO efficiency in other engineering fields [28]. Prior work incorporating user knowledge into BO, however, has mainly targeted the location of the optimum [29,30], whereas encoding response sensitivity as length-scale priors requires prior elicitation, which demands time and statistical expertise and is rarely used in practice [31].

A large language model (LLM) is a natural candidate for this conversion. However, previous optimization studies using LLMs have mainly had the LLM propose designs directly from the observation history or assist candidate generation and surrogate construction within BO [16,32–36]. Because such approaches query the LLM at every iteration with the growing observation history, they increase cost and latency and make the proposals difficult to reproduce. In statistics, by contrast, approaches that use an LLM solely to elicit priors from a task description have been proposed [37,38]. We apply this approach to structural design, using the LLM only as an offline prior-elicitation tool: without access to any analysis results, it elicits a length-scale prior for each design variable from mechanics-based reasoning about the problem description, and these priors are frozen before the search begins.

We propose SKIP-BO (Structural knowledge-informed priors with a kernel ensemble for constrained Bayesian optimization). SKIP-BO consists of an ensemble (TRIO) that combines the acquisition functions of three Matérn kernels with equal weights, and MAP estimation using length-scale priors that an LLM elicits from mechanics information. We apply SKIP-BO to a 25-bar space truss and auxetic slit tubes to evaluate the early convergence speed and the final design quality under a limited analysis budget, and we verify the role of the mechanics-informed priors through control experiments.

The contributions of this study are as follows. (1) We separate GP configuration at the data-scarce early stage into the risk of kernel-form selection and the instability of length-scale estimation, and present SKIP-BO, a constrained BO framework that targets them with an acquisition-level kernel ensemble and MAP estimation with LLM-elicited mechanics-informed priors, respectively; the priors are elicited without any analysis data and frozen before optimization. (2) Through control experiments, we show that the early gain from these priors arises from both the overall length-scale magnitude and the relative ordering of the design variables. (3) We identify whether the priors should be placed on both GPs or on the objective GP only, and show that placing them on the objective GP only is the lower-risk choice. (4) We show that the role of the kernel ensemble depends on the performance difference among single kernels: it guards against the worst kernel choice when the difference is large and overlaps with a length-scale prior when the difference is small.

# 2. Methods

SKIP-BO consists of an ensemble that combines the acquisition functions of different GP kernels and MAP estimation using length-scale priors elicited from structural-mechanics knowledge (**Fig. 1**). This section presents the main formulations and implementation settings; standard BO implementation details and additional validation are provided in the **Supplementary Information (SI; Sections S1–S4)**.

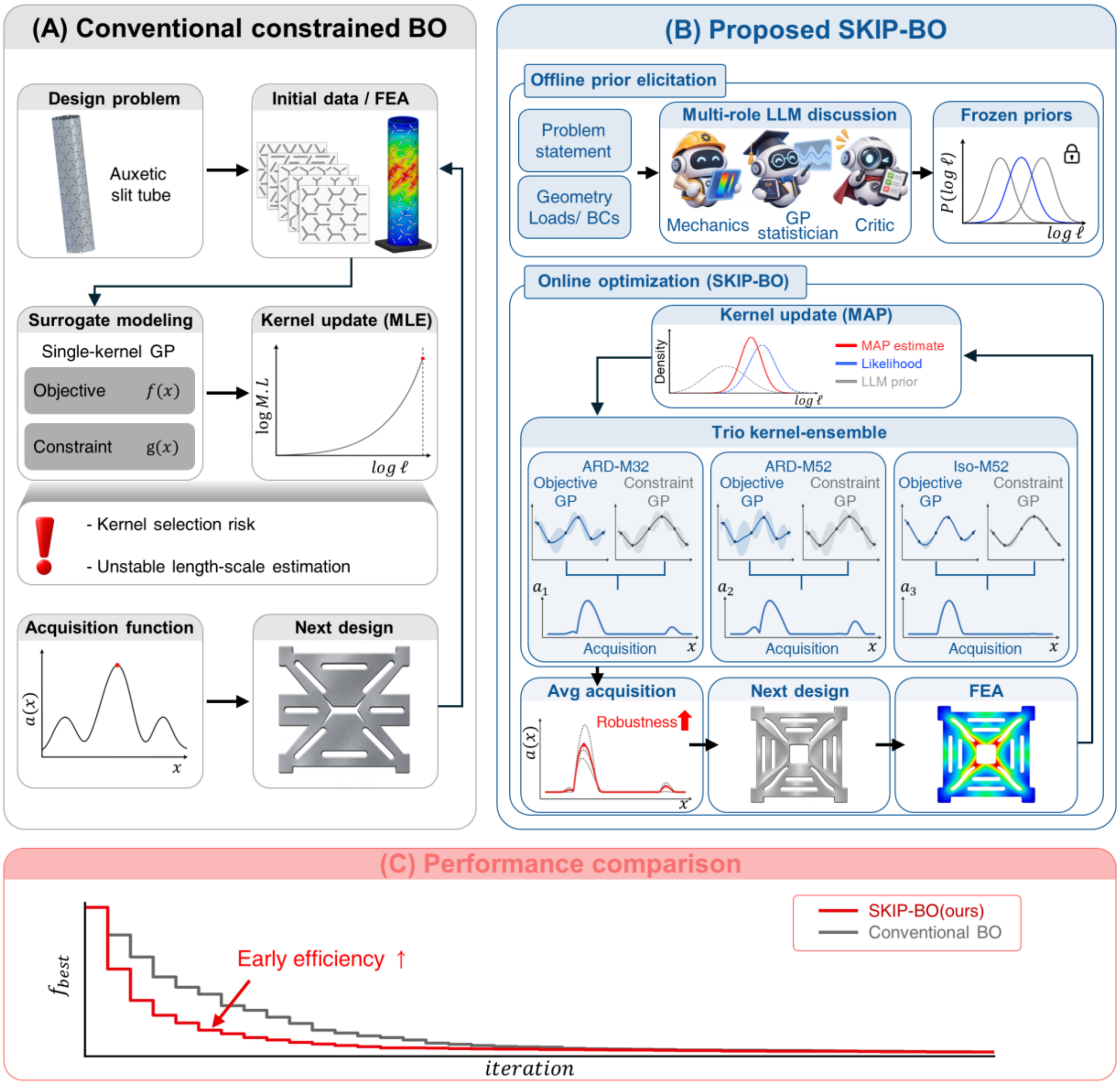

**Figure 1.** Overview of SKIP-BO. (A) Conventional constrained BO with single-kernel GPs for the objective and constraint, whose length-scales are estimated by MLE. (B) SKIP-BO: offline elicitation of length-scale priors by a multi-role LLM discussion, after which the priors are frozen, and online optimization with the three-kernel ensemble (TRIO) fitted by MAP and an averaged acquisition function. (C) Mean best objective value versus BO iteration on the truss problem for SKIP-BO (D) and conventional BO (A) (60 runs each).

## 2.1. Optimization setting and acquisition

We consider the following optimization problem with one black-box constraint on normalized design variables.

$$\min_{\mathbf{x}\in\mathcal{X}} f(\mathbf{x}) \; subject \; to \; c(\mathbf{x}) \geq \beta \quad (1)$$

where $\mathbf{x} \in [0,1]^d$ denotes the normalized design variables, $f(\mathbf{x})$ the objective function, $c(\mathbf{x})$ the black-box constraint response, and $\beta$ the constraint threshold. The design space is $\mathcal{X} = [0,1]^d$, where $d$ is the number of design variables. Known constraints, which can be evaluated without analysis, are used only to screen candidate designs.

After analyzing $N_0$ initial designs from Latin hypercube sampling (LHS) [39], we fit separate GPs to the objective response $y(\mathbf{x}) = logf(\mathbf{x})$ and the constraint response $c(\mathbf{x})$ and update the GPs after each structural analysis, one per BO iteration.

The next analysis point is selected by maximizing the constrained expected improvement (cEI), computed by Monte Carlo from a bivariate distribution that couples the marginal predictive distributions of the objective and constraint GPs through the empirical residual correlation coefficient $\hat{\rho}_t$ (where $t$ is the BO iteration index) [40]. A comparison with the product of the expected improvement and the probability of feasibility, which assumes independence, together with the estimation of the correlation coefficient and the Monte Carlo settings, is given in **Section S1, SI**.

The acquisition function is evaluated on $2^{16}$ Sobol [41] candidates, and the top 10 candidates are used as starting points for local optimization with L-BFGS-B [42]. After checking the known constraints and duplication with previously evaluated points, the design with the maximum acquisition value is analyzed; the same search procedure is applied to all compared settings (**Section S1, SI**).

## 2.2. GP kernels, ensemble and MAP inference

This section first defines the GP surrogates and the three Matérn kernels used in this study, and then describes how SKIP-BO combines them in TRIO and how the length-scales of each member are estimated by MLE or by MAP with mechanics-informed priors.

### 2.2.1. GP surrogates and kernels

We model the objective and constraint functions as separately fitted zero-mean GPs (coupled only through the residual correlation in the acquisition; **Section 2.1**) and standardize the outputs during training. The covariance function is defined by the following Matérn kernel [17].

$$k_{\boldsymbol{\theta}}(\mathbf{x}, \mathbf{x}') = \sigma_{amp}^2 \kappa_\nu(r), \qquad r = \sqrt{\sum_{j=1}^{d} \left( \frac{x_j - x'_j}{\ell_j} \right)^2} \tag{2}$$

where $\sigma_{amp}^2$ is the signal variance, $\ell_j$ is the length-scale of the j-th normalized input axis, and $\nu$ is the Matérn smoothness order. $\boldsymbol{\theta}$ is the vector of kernel hyperparameters ($\sigma_{amp}^2$ and $\ell_j$), $r$ is the distance between two inputs scaled by the length-scales, and $\kappa_\nu$ is the Matérn correlation function in Eq. (3). A smaller length-scale allows the response to vary more rapidly along the corresponding axis.

$$\kappa_{3/2}(r) = \left(1 + \sqrt{3}r\right)\exp\left(-\sqrt{3}r\right), \qquad \kappa_{5/2}(r) = \left(1 + \sqrt{5}r + \frac{5}{3}r^2\right)\exp\left(-\sqrt{5}r\right) \tag{3}$$

We consider both the difference in smoothness between Matérn-3/2 and Matérn-5/2 and the difference between ARD and isotropic length-scales (**Table 1**).

Given the observed data $\mathcal{D}_t = \{(\mathbf{x}_i, z_i)\}_{i=1}^{n_t}$, the predictive mean and variance of the GP are

$$\mu(\mathbf{x}) = \mathbf{k}_{\mathbf{x}}^{\top} \mathbf{K}_{\boldsymbol{\theta}}^{-1} \mathbf{z}, \qquad s^2(\mathbf{x}) = k_{\boldsymbol{\theta}}(\mathbf{x}, \mathbf{x}) - \mathbf{k}_{\mathbf{x}}^{\top} \mathbf{K}_{\boldsymbol{\theta}}^{-1} \mathbf{k}_{\mathbf{x}} \tag{4}$$

where $\mathbf{x}_i$ and $z_i$ are the input and standardized response of the $i$-th observation, $n_t$ is the number of observations up to iteration $t$, and $\mu(\mathbf{x})$ and $s^2(\mathbf{x})$ are the predictive mean and variance. In addition, $\mathbf{z}$ is the vector of standardized responses, $\mathbf{k}_{\mathbf{x}}$ is the covariance vector between the prediction point and the observed points, and $\mathbf{K}_{\boldsymbol{\theta}}$ is the kernel matrix with a fixed nugget ($10^{-6}$) added. Because the structural analyses are deterministic, the observation noise variance is not learned.

### 2.2.2. Acquisition-level kernel ensemble

The three kernels (iso-M52, ARD-M32, and ARD-M52) are applied independently to the objective and constraint GPs (**Table 1**).

**Table 1**. GP kernel configurations used in this study.

| Kernel | Matérn smoothness | Length-scale parameterization |
| --- | --- | --- |
| iso-M52 | $\nu = 5/2$ | one length-scale shared by all design variables |
| ARD-M32 | $\nu = 3/2$ | one length-scale per design variable (ARD) |
| ARD-M52 | $\nu = 5/2$ | one length-scale per design variable (ARD) |

ARD-M52 suits smooth responses with variable-dependent sensitivity, ARD-M32 suits responses that change sharply (e.g., near constraint boundaries or deformation-mode transitions), and iso-M52, with the fewest hyperparameters, remains stable when data are scarce. Because the response form is unknown before optimization, TRIO combines all three so that adequate performance is obtained in most problems without selecting a kernel in advance.

For each member $m$, the acquisition function $\alpha_m(\mathbf{x}; \hat{\rho}_t)$ is computed from its pair of objective and constraint GPs, and the member acquisition functions are averaged with equal weights.

$$\alpha(\mathbf{x}) = \frac{1}{M} \sum_{m=1}^{M} \alpha_m (\mathbf{x}; \hat{\rho}_t) \qquad (5)$$

where $M$ is the number of kernels in the ensemble and $\alpha_m$ is the acquisition function of the $m$-th member. In TRIO, $M = 3$, and the ensemble combines acquisition functions rather than kernels or GP predictive distributions. Each member therefore retains its own kernel assumptions, and the risk of selecting a single kernel in advance is spread across members. However, the length-scales of each member are still estimated from the same small dataset.

### 2.2.3. MLE and mechanics-informed MAP

In MLE, the kernel hyperparameters $\boldsymbol{\theta}$ are estimated by maximizing the marginal likelihood.

The log marginal likelihood of the standardized responses $\mathbf{z}$ is

$$\log p(\mathbf{z} \mid \mathbf{X}, \boldsymbol{\theta}) = -\frac{1}{2}\mathbf{z}^{\top}\mathbf{K}_{\boldsymbol{\theta}}^{-1}\mathbf{z} - \frac{1}{2}\log|\mathbf{K}_{\boldsymbol{\theta}}| - \frac{n}{2}log(2\pi) \tag{6}$$

where $\mathbf{X}$ is the input matrix of the observed points and $n$ is the number of observations ($n = n_t$). Because the MLE of ARD length-scales can become unstable when initial data are scarce, MAP estimation places independent normal priors on the log length-scales.

$$\log \ell_j \sim \mathcal{N}(\mu_j, \sigma_j^2), \qquad j = 1, \ldots, d \tag{7}$$

where $\mu_j$ and $\sigma_j$ are the center and width of the log length-scale prior, respectively, and the length-scale at the prior center is $\exp(\mu_j)$.

$$\hat{\boldsymbol{\theta}}_{MAP} = \underset{\boldsymbol{\theta}}{argmax} \left[ \log p(\mathbf{z} \mid \mathbf{X}, \boldsymbol{\theta}) - \frac{1}{2}\sum_{j=1}^{d}\left(\frac{\log \ell_j - \mu_j}{\sigma_j}\right)^2 \right] \tag{8}$$

MAP estimation maximizes the sum of the log marginal likelihood and the log length-scale prior, as in Eq. (8). For both MLE and MAP, we use multi-start L-BFGS-B within the hyperparameter search range $[10^{-3}, 10^{3}]$, and no prior is placed on the kernel amplitude.

Different axis-wise priors $(\mu_j, \sigma_j)$ are applied to the objective and constraint GPs. For the isotropic kernel, a single prior obtained by averaging the log centers and widths of the axis-wise priors is used. In addition to the LLM-elicited priors (**Section 2.3**), Eq. (7) is also used with the generic prior defined in **Section 2.5.1**, which serves as the comparison baseline.

## 2.3. LLM-based mechanics-informed prior elicitation

We construct design-variable-specific length-scale priors from the structural-mechanics reasoning of an LLM (**Fig. 1**). The procedure consists of three stages: problem definition and provision of mechanics information, multi-role reasoning, and prior generation.

### 2.3.1. Mechanics information and prior targets

The LLM is provided with the structural geometry, loads and boundary conditions, the definitions of the normalized design variables, the objective and constraint functions, relevant mechanics descriptions, and the meaning of ARD length-scales. For each response, the LLM infers the scale of response variation along each design variable and reports it as a length-scale center with a confidence level. The reference kernel for this reasoning is fixed to ARD-M52, but the elicited priors are applied to all members of the ensemble. Structural analysis results, known optimal solutions, and BO histories are excluded from the LLM input, and the elicited priors are frozen before BO starts.

### 2.3.2. Multi-role elicitation and validation

A mechanics expert assesses the response mechanism associated with each design variable, a GP statistician converts this assessment into length-scale values, and a critic checks the consistency between the mechanical rationale and the values. One elicitation run consists of the same seven LLM calls for both problems: the mechanics expert's analysis of response mechanisms, the GP statistician's length-scale proposal, the critic's first review, revisions by the mechanics expert and the GP statistician in response to the review, and the critic's second review, after which the GP statistician outputs the final prior. The final output is constrained to a predefined JSON schema, and its format and value ranges are validated.

This procedure was finalized for both problems before any main-study BO run. The same LLM (gpt-6-astra) was used for all calls, and the priors for the tube and the truss were generated and frozen on September 22 and October 4, 2026 (UTC), respectively. The role-specific prompts, call sequence, and execution logs are given in **Section S2, SI**.

### 2.3.3. Prior aggregation and freezing

For each problem, the length-scale centers elicited by the LLM in three independent runs are aggregated in log space.

$$\mu_j^{(q)} = median_{r=1,2,3}\left[\log \ell_{j,r}^{(q)}\right], \quad q \in \{y, c\} \tag{9}$$

where $\ell_{j,r}^{(q)}$ is the length-scale center elicited in run $r$ for response $q$ ($y$ for the objective and $c$ for the constraint) along axis $j$. For response $q$ and axis $j$, we use the median of the three log centers. The width $\sigma_j^{(q)}$ is set to 0.8, 0.9, and 1.0 for the confidence levels high, medium, and low, respectively. These settings reflect that the confidence ratings of the LLM are not statistically calibrated probabilities and prevent the priors from acting as overly strong constraints. The axis-wise prior values are listed in **Table S5, SI**. The log range of the axis-wise centers across the three runs was at most 0.69, smaller than every prior width (**Table S6, SI**). For the truss, replacing these widths with $\sigma = 1$ on every axis did not significantly change the performance of D-O at any iteration (Table S37, SI).

The final priors for the objective and constraint GPs were fixed before all main-study BO runs**.** To examine how the structure of the elicitation procedure affects the result, we additionally ran, post hoc, a single-prompt procedure that places the same instructions in one prompt and obtains the priors with one LLM call per run (Section S2.6, SI).

## 2.4. Structural benchmark problems

To evaluate the effects of the multi-kernel ensemble and LLM-informed MAP estimation, we consider two constrained optimization problems that differ in analysis cost and structural characteristics (**Fig. 2**). The first is the stiffness optimization of a space truss with a low analysis cost, which we use for systematic performance evaluation through many repeated runs. The second is the design of auxetic slit tubes, whose FE analyses are relatively expensive, which we use to assess the practicality of SKIP-BO under a limited analysis budget.

### 2.4.1. Stiffness optimization of a 25-bar space truss

The first problem is the 10-node, 25-bar space truss of Couceiro et al. [43], whose design variables are the cross-sectional areas of eight member groups defined by symmetry ($d = 8$). The material is aluminum with an elastic modulus of 69 GPa and a density of 2770 $kg/m^3$, and the four bottom nodes are fixed. The responses under a symmetric load case (LC1) and an asymmetric load case that induces torsion (LC2) are computed by three-dimensional linear truss analysis (nodal coordinates, member groups, allowable stresses, and load cases are listed in **Tables S12–S14, SI**).

We reformulated the original weight-minimization problem as one that redistributes a fixed weight budget (494.55 kg) among the member groups to minimize the LC1 compliance while satisfying the stress and displacement limits under LC2. The cross-sectional areas are normalized on a logarithmic scale.

$$A_j = 8.50 \left( \frac{53.13}{8.50} \right)^{x_j} \; cm^2, \qquad x_j \in [0,1] \tag{10}$$

where $A_j$ is the cross-sectional area of the $j$-th member group. The cross-sectional areas of every candidate design are projected onto the same weight-budget surface. The objective is the LC1 compliance normalized by that of the uniform-section design, and the constraint response aggregates the 68 utilization ratios for tensile and compressive stresses and nodal displacements under LC2 using the Kreisselmeier–Steinhauser (KS) function [44].

$$f(\mathbf{x}) = \frac{\mathbf{F}_1^{\mathsf{T}} \mathbf{u}_1}{C_{1,ref}}, \quad c(\mathbf{x}) = -KS_{100}(\mathbf{r}_{LC2}) \geq -\tau, \quad \tau \in \{0.9, 0.8, 0.75\} \tag{11}$$

where $\mathbf{F}_1$ and $\mathbf{u}_1$ are the load and nodal displacement vectors of LC1, $C_{1,ref}$ is the LC1 compliance of the uniform-section design, and $\mathbf{r}_{LC2}$ is the vector of utilization ratios under LC2. $\mathrm{KS}_{100}(\mathbf{r}) = \max_i r_i + \frac{1}{100} \ln \sum_i \exp\left[100\left(r_i - \max_k r_k\right)\right]$ is a smooth upper bound on the maximum utilization ratio, and the constraint threshold in Eq. (1) corresponds to $\beta = -\tau$. The stress and displacement conditions under LC1 are checked deterministically after evaluation. The reference design for each $\tau$ is the numerical solution obtained by multi-start sequential least squares programming (SLSQP) from 100 initial points with the same solver (**Table S15, SI**); the budget projection, constraint definitions, and solver verification are described in **Section S3, SI**.

### 2.4.2. Stiffness-ratio optimization of auxetic slit tubes

The second problem is the stiffness-ratio optimization of thin-walled tubes with Triangular and Hexa-triangular slit patterns [2,45]. Such designs, which tune structural stiffness through slit patterns, are a form of flexible mechanical metamaterials and kirigami structures [46,47]. The tube has an outer diameter of 1.83 mm, a thickness of 0.16 mm, and a length of about 50 mm, and the ratio of the bending stiffness $EI$ to the torsional stiffness $GJ$ varies with the arrangement of the slits and hinges (**Fig. 2(B)**).

The design variables are four dimensionless quantities, HR (horizontal hinge thickness ratio), HRV (inclined hinge thickness ratio), AR (subunit aspect ratio), and SR (slit width ratio) ($d = 4$), each defined in **Fig. 2(B)**. Their relationship to the normalized input $x_1, \ldots, x_4 \in [0,1]$ is

$$\mathrm{HR}=0.1+0.8\mathrm{x}_1, \quad \mathrm{HRV}=0.1+0.8\mathrm{x}_2, \quad \mathrm{AR}=2^{-2+5\mathrm{x}_3}, \quad \mathrm{SR}=0.02+0.16\mathrm{x}_4 \tag{12}$$

The ranges of the variables are $HR, HRV \in [0.1,0.9]$, $AR \in [2^{-2}, 2^{3}]$, and $SR \in [0.02,0.18]$, and AR is normalized on a logarithmic scale.

The known geometric constraints are geometric feasibility conditions on slit length, slit intersection, and minimum clearance, and they are applied to every candidate design before analysis (**Section S4, SI**).

The structural responses EI and GJ are obtained from separate bending and torsion analyses using linear shell FE models in Abaqus. The material is SUS304 (E = 193 GPa, ν = 0.3); the slit-tip mesh, boundary conditions, and model setup are summarized in **Section S4, SI**.

The reliability of the analysis model was verified by reproducing literature designs and by independent validation designs. For 15 of the 18 literature designs (including six rectangular-pattern designs from [2]), the stiffness ratios agreed within 2.5%, and for the 10 independent validation designs (including three rectangular designs), they agreed within 1%. Mesh convergence and the reproduction of the literature designs are reported in **Tables S16–S17, SI**.

The objective is the stiffness ratio EI/GJ, and the constraint is defined as the fraction of bending stiffness retained relative to the unslit tube.

$$f(\mathbf{x}) = \frac{EI}{GJ}, \quad c(\mathbf{x}) = B^{*} = \frac{EI}{EI_0} \geq \beta, \quad \beta \in \{0.05,0.30,0.60\} \tag{13}$$

where $EI_0$ is the bending stiffness of the unslit tube. The reference designs for the six conditions combining two patterns and three $\beta$ levels were obtained by re-evaluating the optimal designs of [2] with the present FE model (**Table S18, SI**). For Hexa-triangular $\beta = 0.05$ and 0.30, however, the literature designs violate the constraint in the present model, so the best feasible design found across the entire main study is used as the reference design.

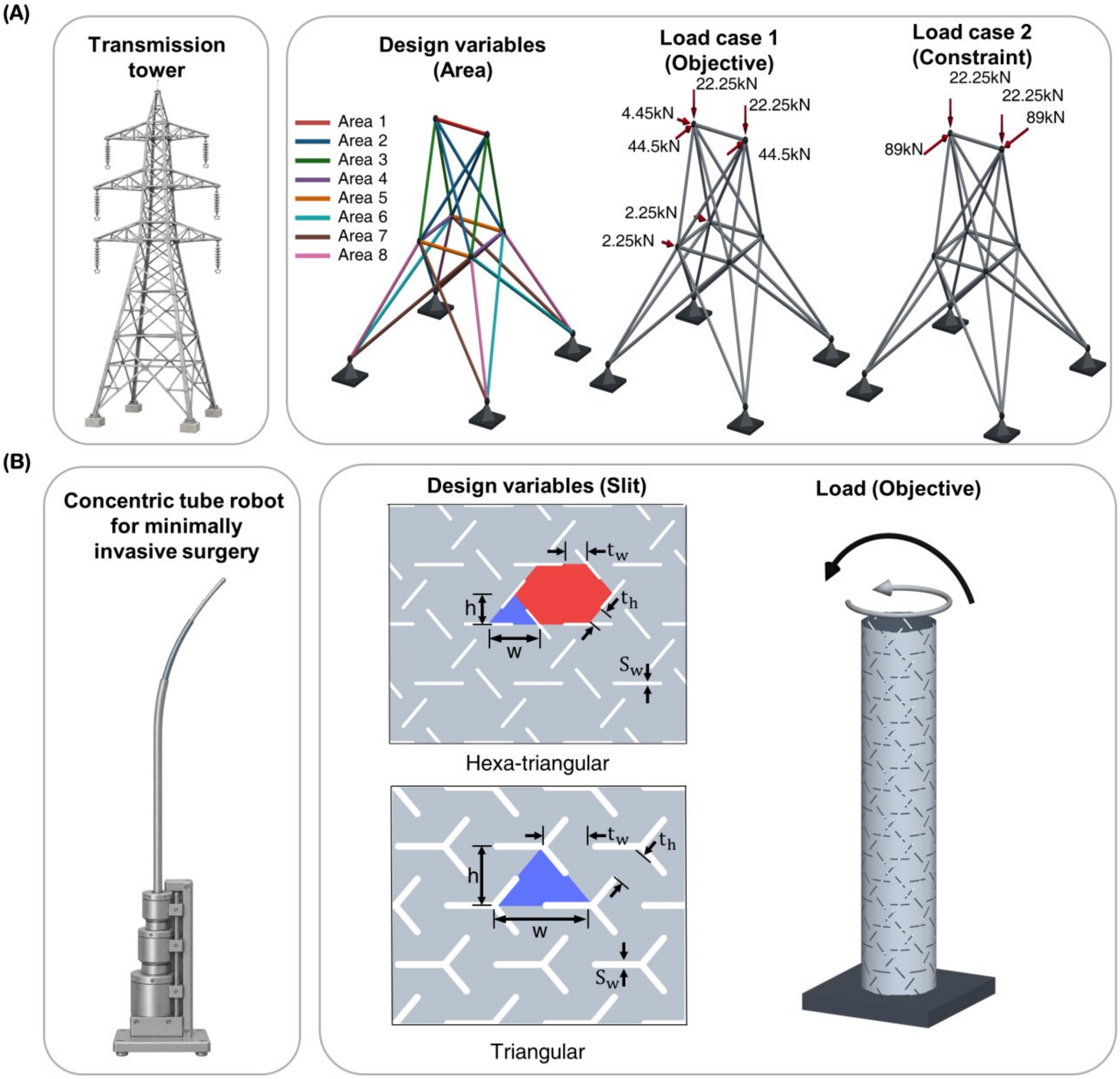

**Figure 2**. Benchmark structures. (A) 25-bar space truss: geometry (left) and the eight member groups A1–A8 (middle). Load cases LC1 and LC2 (right). (B) Auxetic slit tube (left), unfolded Hexa-triangular and Triangular slit patterns (middle), and bending and torsion loading (right). The shaded regions mark the subunits (red: hexagonal; blue: triangular), with subunit base width w, height h, horizontal hinge thickness $t_w$, inclined hinge thickness $t_h$ and slit width $s_w$. These dimensions follow from the four dimensionless design variables $HR = t_w/w, HRV = t_h/c, AR = h/w, SR = s_w/w$, where c is the length of the inclined side.

## 2.5. Experimental configurations and evaluation protocol

We evaluate the effects of the kernel ensemble and LLM-informed MAP step by step on the two benchmarks of **Section 2.4**. All settings use the same initial designs, acquisition function, and analysis budget, so that the effects of the kernel and prior settings can be compared directly.

### 2.5.1. Baseline methods and primary comparisons

**Table 2** summarizes the primary settings. They comprise three single kernels with MLE (**A**, **A-M32**, and **A-iso**), the three-kernel ensemble TRIO (**B**), MAP-based TRIO with a generic prior (**C** and **C-O**), and MAP-based TRIO with LLM-elicited priors (**D** and **D-O**). As the generic prior, we use the dimension-scaled log-normal prior [26] $\ell_j \sim \text{LogNormal}\left(\sqrt{2} + \frac{1}{2}\ln d\,,\ \sqrt{3}\right)$, which we adopt as the reference because it is the standard default for regularizing GP length-scales in BoTorch [48]. Because this prior is defined on the length-scale itself, it corresponds to the normal prior of Eq. (7) on the log length-scale with $\mu_j = \sqrt{2} + \frac{1}{2}\ln d - 3$ and $\sigma_j = \sqrt{3}$, and the MAP objectives of the two representations are identical. The corresponding prior center $\exp(\mu_j)$ is the mode of the log-normal distribution: 0.58 for the truss $(d = 8)$ and 0.41 for the tube $(d = 4)$.

C and D apply MAP to both the objective and constraint GPs, whereas C-O and D-O apply MAP to the objective GP only. D and D-O are the two configurations of SKIP-BO, which differ in whether the LLM-elicited priors are applied to both GPs or to the objective GP only; the recommended default configuration is discussed in **Section 4.2**. B, C, and C-O are comparison settings obtained from SKIP-BO by removing the LLM-elicited priors (B) or replacing them with the generic prior (C and C-O). Accordingly, we assess the effect of the kernel configuration by comparing the single kernels with B, the effect of the prior source (generic vs. LLM) through C→D and C-O→D-O, and the effect of where the prior is applied through C→C-O and D→D-O. The post hoc controls and baselines used to identify the source of the prior effect are described in **Section 2.5.2**.

**Table 2.** Optimization settings compared in this study: primary settings (upper block) and post hoc controls (lower block), with the kernel set, hyperparameter estimator and length-scale prior for the objective / constraint GP. D and D-O are the two configurations of SKIP-BO; B, C and C-O are ablations of SKIP-BO. Details of the controls are given in Sections S2.6 and S5–S6, SI.

| **Setting** | **Kernel**<br>(objective /constraint) | **Estimation**<br>(objective /constraint) | **Prior**<br>(objective /constraint) |
| --- | --- | --- | --- |
| A | ARD-M52 / ARD-M52 | MLE / MLE | None / None |
| A-M32 | ARD-M32 / ARD-M32 | MLE / MLE | None / None |
| A-iso | iso-M52 / iso-M52 | MLE / MLE | None / None |
| B | TRIO / TRIO | MLE / MLE | None / None |
| C | TRIO / TRIO | MAP / MAP | Generic / Generic |
| C-O | TRIO / TRIO | MAP / MLE | Generic / None |
| D | TRIO / TRIO | MAP / MAP | LLM / LLM |
| D-O | TRIO / TRIO | MAP / MLE | LLM / None |
| Cm | TRIO / TRIO | MAP / MAP | Magnitude-matched generic / Magnitude-matched generic |
| C-O-M | TRIO / TRIO | MAP / MLE | Magnitude-matched generic / None |
| Ds1–Ds5 | TRIO / TRIO | MAP / MAP | Axis-permuted LLM / Axis-permuted LLM |
| D-O′ | TRIO / TRIO | MAP / MLE | Axis-reversed LLM / None |
| D′ | TRIO / TRIO | MAP / MAP | Axis-reversed LLM / Axis-reversed LLM |
| Ab | ARD-M52 / ARD-M52 | MAP / MAP | Generic / Generic |
| FB | ARD-M52 / ARD-M52 | Fully Bayesian (NUTS) / Fully Bayesian (NUTS) | Generic / Generic |
| B-DUO | DUO / DUO | MLE / MLE | None / None |
| D-DUO | DUO / DUO | MAP / MAP | LLM / LLM |
| D-O-DUO | DUO / DUO | MAP / MLE | LLM / None |
| Ad | ARD-M52 / ARD-M52 | MAP / MAP | LLM / LLM |
| Ad-O | ARD-M52 / ARD-M52 | MAP / MLE | LLM / None |
| D-single | TRIO / TRIO | MAP / MAP | LLM (single-prompt) / LLM (single-prompt) |

| **Setting** | **Kernel**<br>(objective /constraint) | **Estimation**<br>(objective /constraint) | **Prior**<br>(objective /constraint) |
| --- | --- | --- | --- |
| D-O-single | TRIO / TRIO | MAP / MLE | LLM (single-prompt) / None |

### 2.5.2. Controls for LLM-informed priors

To determine whether the gain from the LLM-elicited priors stems from the overall length-scale magnitude that the priors induce or from their design-variable-specific assignment, we compared D and D-O with two types of controls (**Table 2**). First, the magnitude-matched controls (**Cm** and **C-O-M**) apply to every design variable a prior centered at the geometric mean of the LLM-elicited centers for each response; the widths retain the axis-wise values of the LLM-elicited priors. Second, the axis-permuted controls keep the set of (center, width) values of the LLM-elicited priors of D or D-O but change their assignment to the design variables, thereby isolating the effect of assignment while preserving the magnitude and distribution of the priors.

For the truss, we compared Cm and five random permutations (**Ds1–Ds5**) with D, whose early improvement over the generic prior was significant. For the tube, the setting with the lower final mean gap between D and D-O in each condition served as the reference setting: in five conditions, D-O was compared with C-O-M and with the axis-reversed permutation (**D-O′**), and in Hexa-triangular $\beta = 0.05$, D was compared with Cm and **D′**. Given the cost of FE analysis, only the reversed assignment was used as the permutation for the tube. In addition, to examine whether marginalizing hyperparameter uncertainty instead of using an informative prior yields the same early gain, we added for the truss a fully Bayesian baseline (**FB**) that marginalizes the hyperparameters with the No-U-Turn Sampler (NUTS) [49] under the generic prior, and a baseline (**Ab**) that uses the same single kernel and prior with MAP estimation. For the truss, we also ran B, D, and D-O with a two-kernel ensemble of ARD-M52 and ARD-M32 that omits iso-M52 (**B-DUO**, **D-DUO**, and **D-O-DUO**) to check whether the gain from the LLM-elicited priors persists without the full three-kernel ensemble. These two-kernel settings are not candidate methods: retaining two of the three kernels is itself a kernel selection, which is possible here only because the same two kernels gave the lowest final gaps in all truss conditions (**Table 3**), whereas the best kernel varied across conditions for the tubes (**Section 3.2.1**). Likewise, Ad and Ad-O apply the LLM-elicited priors of D and D-O to the single ARD-M52 kernel of A to check the same for a single kernel; they are not candidate methods either, because fixing

ARD-M52 is itself a kernel choice. Because these controls were designed after the main results were obtained, they are post hoc and should be interpreted as exploratory. The permutation rules and the magnitude-matched prior values are given in **Section S5, SI**, and the settings of FB, Ab, the two-kernel settings, and Ad and Ad-O in Section S6, SI.

### 2.5.3. Experimental settings and performance evaluation

For the truss, each run starts from $N_0 = 10$ LHS initial designs and performs 40 iterations, for each combination of three constraint levels ($\tau = 0.75, 0.8, 0.9$) and 20 initial designs. For the tube, each run likewise starts from $N_0 = 10$ initial designs and performs 20 iterations, for each combination of two patterns (Hexa-triangular and Triangular), three constraint levels ($\beta = 0.05, 0.30, 0.60$), and four initial designs. All settings in the same condition share the same initial designs and random seeds.

Performance is measured by the relative gap between the objective value of the best feasible design found up to each iteration and the reference objective value, hereafter the reference-relative gap or simply the gap.

$$g_t = 100 \frac{f_t^* - f_{ref}}{f_{ref}} \ [\%] \tag{14}$$

where $f_t^*$ is the objective value of the best feasible design after $t$ iterations and $f_{ref}$ is the reference objective value of the condition. We report the gaps at both early and final iterations, and each pair of settings is compared by the Wilcoxon signed-rank test [50] on the paired gap differences from the same initial designs. To control the chance of spurious significance when several contrasts are tested together, Holm correction [51] is applied to the p-values of the primary contrasts (C→D, C-O→D-O, and C→C-O) for each problem and iteration. The scope of Holm correction in the control analyses is summarized in **Section S5.4, SI**; all other comparisons report uncorrected p-values as descriptive comparisons. Early convergence is compared using the mean gap curves over iterations 1–10.

# 3. Results

This section is organized in three parts. **Section 3.1** presents the optimized designs obtained for the two structural problems and their structural characteristics. **Section 3.2** examines the performance variation caused by the choice of a single kernel and compares how the multi-kernel ensemble TRIO and its combination with the LLM-elicited priors affect optimization performance. **Section 3.3** examines the role of the information provided by the LLM-elicited priors using generic, magnitude-matched, and axis-permuted controls and a fully Bayesian baseline. Performance metrics and statistical tests follow **Section 2.5.3**.

## 3.1. Application to structural design problems and optimization results

We first examine the final designs obtained for the two structural problems and their structural implications. This section presents representative designs of the two SKIP-BO configurations, D, which applies the LLM-elicited priors to both GPs, and D-O, which applies them to the objective GP only, focusing on the final objective performance relative to the reference design of each problem. Convergence speed and statistical comparisons across settings are addressed in **Sections 3.2–3.3.**

### 3.1.1. Truss structural optimization

At all three constraint levels of the truss ($\tau = 0.90$, 0.80, and 0.75), D and D-O obtained feasible final designs from every initial design. The mean gap in final LC1 compliance relative to the reference design was 0.83–0.99% for D and 0.75–0.93% for D-O (**Table 3**). SKIP-BO thus achieved LC1 stiffness close to that of the numerical reference design while satisfying the LC2 safety requirement within a limited analysis budget.

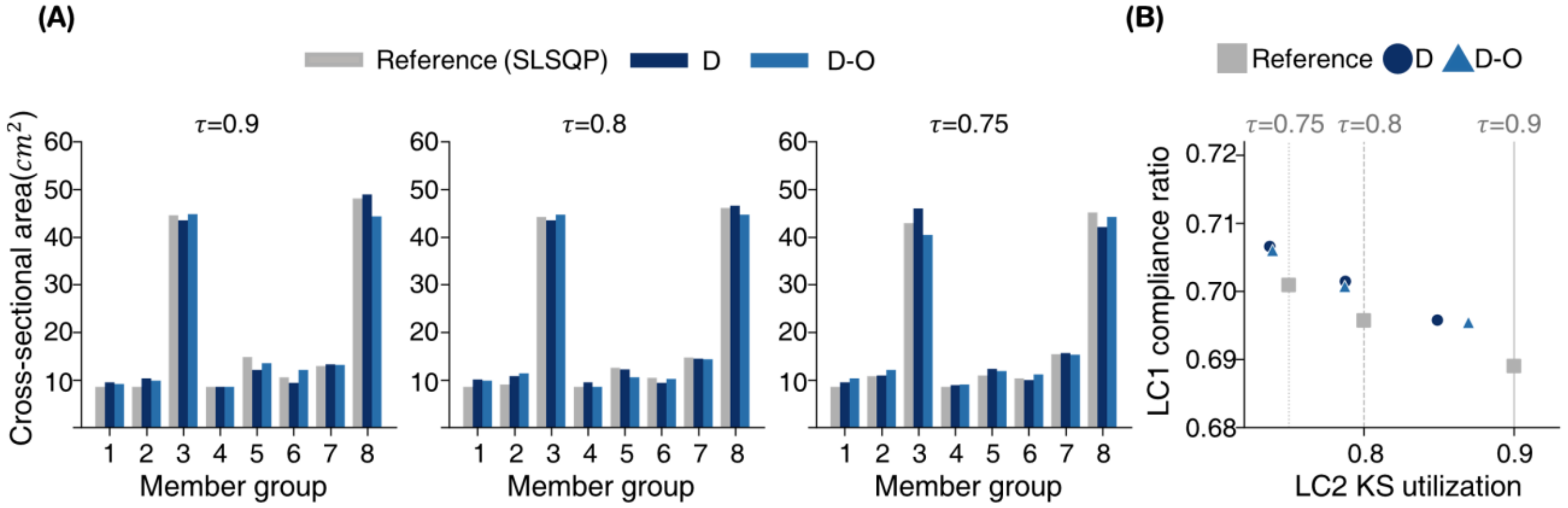

**Figure 3.** Truss optimization results obtained using D and D-O. (A) Reference (SLSQP) and representative optimized designs for $\tau = 0.90$, 0.80 and 0.75, showing the cross-sectional area of each member group. (B) LC1 compliance ratio and LC2 KS utilization of the reference and representative optimized designs; vertical lines mark $\tau$. Representative designs are taken from runs with near-median final gaps.

**Fig. 3(A)** compares the cross-sectional areas of each member group in the reference design and in the representative D and D-O designs at each $\tau$. As $\tau$ decreased from 0.90 to 0.75, member groups A2 and A7 became larger and A3, A5, and A8 became smaller in the reference design. The representative D and D-O designs reproduced the increase in A2 and A7 and the decrease in A8, whereas the changes in A3 and A5 were less consistent across the two settings. The reallocation in the reference design indicates that, within the fixed weight budget, the allocation favorable to LC1 stiffness competes with the safety requirement under the LC2 torsional load. This reallocation, however, can be interpreted as a change in the overall response under the load cases rather than as the load-transfer mechanism of any particular member group. In **Fig. 3(B)**, the representative designs satisfy the KS utilization limit at each $\tau$ and show compliances 0.7–1.0% higher than those of the reference design.

### 3.1.2. Patterned tube optimization

For the patterned tubes, D and D-O also obtained feasible final designs at all constraint levels of both patterns. In the Triangular pattern, some individual runs reached lower stiffness ratios than the literature reference designs (**Table S19, SI**).

In the Triangular pattern, a lower $\beta$ permits a larger reduction in bending stiffness and thus allows more extreme combinations of slit dimensions to be explored; as $\beta$ increases, the room for lowering the stiffness ratio narrows. At $\beta = 0.60$, D-O reached a mean gap of −1.86%, obtaining feasible designs with lower stiffness ratios than the reference design (**Table 3**).

In the Hexa-triangular pattern, the standard deviation of the final gap across initial designs was large, particularly at low $\beta$ (**Table 3**). At $\beta = 0.05$, the final mean gap of D was lower than that of D-O, whereas at $\beta = 0.30$ and 0.60 that of D-O was lower. This condition dependence is discussed in **Section 4.2**.

**Fig. 4**(A,B) shows representative final slit geometries for the two patterns. The optimal designs did not converge to a single geometric rule; the combination of hinge ratios, subunit aspect ratio, and slit width varied with the pattern and $\beta$. This means that a low stiffness ratio is not obtained simply by enlarging the slits but requires the hinge and slit dimensions to be adjusted jointly while maintaining the lower bound on bending stiffness. The EI/GJ and $B^*$ values shown below each geometry quantify this relation between the constraint and performance.

**Fig. 4**(C,D) shows the convergence histories for each condition. For both patterns, a lower $\beta$ led to larger initial gaps, larger variation across initial designs, and slower convergence, and the relative performance of D and D-O depended on the condition. In particular, at Triangular $\beta = 0.05$, D-O reduced the gap to 2.98% within five iterations, whereas D remained above 50% until about the seventh iteration; at Hexa-triangular $\beta = 0.05$, D reached a lower gap than D-O after about 13 iterations. The causes of these differences are discussed in **Section 4.2**.

These two examples show that SKIP-BO is applicable both to a space truss with a fixed weight budget and to thin-walled tubes with local slit patterns. The next section analyzes how sensitive the path to these final designs is to the choice of kernel and prior.

**Table 3.** Final best-feasible reference-relative objective gap (%) for the eight optimization settings (truss: after 40 BO iterations, 20 initial designs; tube: after 20 BO iterations, 4 initial designs). Values are means ± standard deviations across initial designs. Negative values indicate designs better than the reference. † Reference = best feasible design found across the main-study runs (the published design does not satisfy the constraint under our FE model; **Section 2.4.2**).

| Problem | Condition | A | A-M32 | A-iso | B | C | C-O | D | D-O |
| --- | --- | --- | --- | --- | --- | --- | --- | --- | --- |
| **Truss** | $\tau = 0.90$ | 0.99 ± 0.24 | 0.99 ± 0.33 | 1.29 ± 0.36 | 1.05 ± 0.21 | 0.97 ± 0.20 | 0.86 ± 0.26 | 0.99 ± 0.17 | 0.93 ± 0.19 |
| **Truss** | $\tau = 0.80$ | 0.99 ± 0.30 | 0.88 ± 0.34 | 1.03 ± 0.30 | 0.93 ± 0.28 | 0.85 ± 0.25 | 0.80 ± 0.26 | 0.83 ± 0.28 | 0.75 ± 0.26 |
| **Truss** | $\tau = 0.75$ | 0.96 ± 0.34 | 0.95 ± 0.37 | 1.52 ± 0.54 | 0.96 ± 0.37 | 0.93 ± 0.33 | 0.85 ± 0.28 | 0.92 ± 0.36 | 0.90 ± 0.37 |
| **Triangular** | $\beta = 0.05$ | 3.69 ± 2.60 | 12.58 ± 12.29 | 8.98 ± 6.64 | 1.51 ± 5.01 | 5.95 ± 13.32 | 6.42 ± 17.00 | 6.53 ± 9.06 | 0.62 ± 2.47 |
| **Triangular** | $\beta = 0.30$ | 2.87 ± 1.23 | 2.27 ± 1.35 | 4.32 ± 1.95 | 2.93 ± 1.71 | 1.92 ± 0.95 | 4.68 ± 3.45 | 3.69 ± 3.11 | 3.16 ± 1.39 |
| **Triangular** | $\beta = 0.60$ | −0.92± 1.74 | −1.55 ± 0.25 | −1.21 ± 0.80 | −1.74 ± 0.37 | −1.15 ± 0.26 | −1.11 ± 0.67 | −1.21 ± 0.96 | −1.86 ± 0.41 |
| **Hexa-triangular** | $\beta = 0.05$† | 8.13 ± 8.45 | 7.33 ± 7.40 | 22.57 ± 12.24 | 14.75 ± 7.55 | 10.66 ± 7.81 | 9.80 ± 9.93 | 6.00 ± 4.78 | 8.99 ± 9.65 |
| **Hexa-triangular** | $\beta = 0.30$† | 2.16 ± 1.81 | 1.96 ± 0.56 | 3.82 ± 1.53 | 6.03 ± 2.80 | 5.18 ± 2.57 | 3.20 ± 1.52 | 2.64 ± 1.97 | 2.35 ± 2.10 |
| **Hexa-triangular** | $\beta = 0.60$ | 0.92 ± 0.24 | 1.08 ± 0.78 | 3.76 ± 3.70 | 1.84 ± 1.11 | 1.48 ± 0.82 | 1.93 ± 1.03 | 2.24 ± 0.86 | 1.19 ± 0.39 |

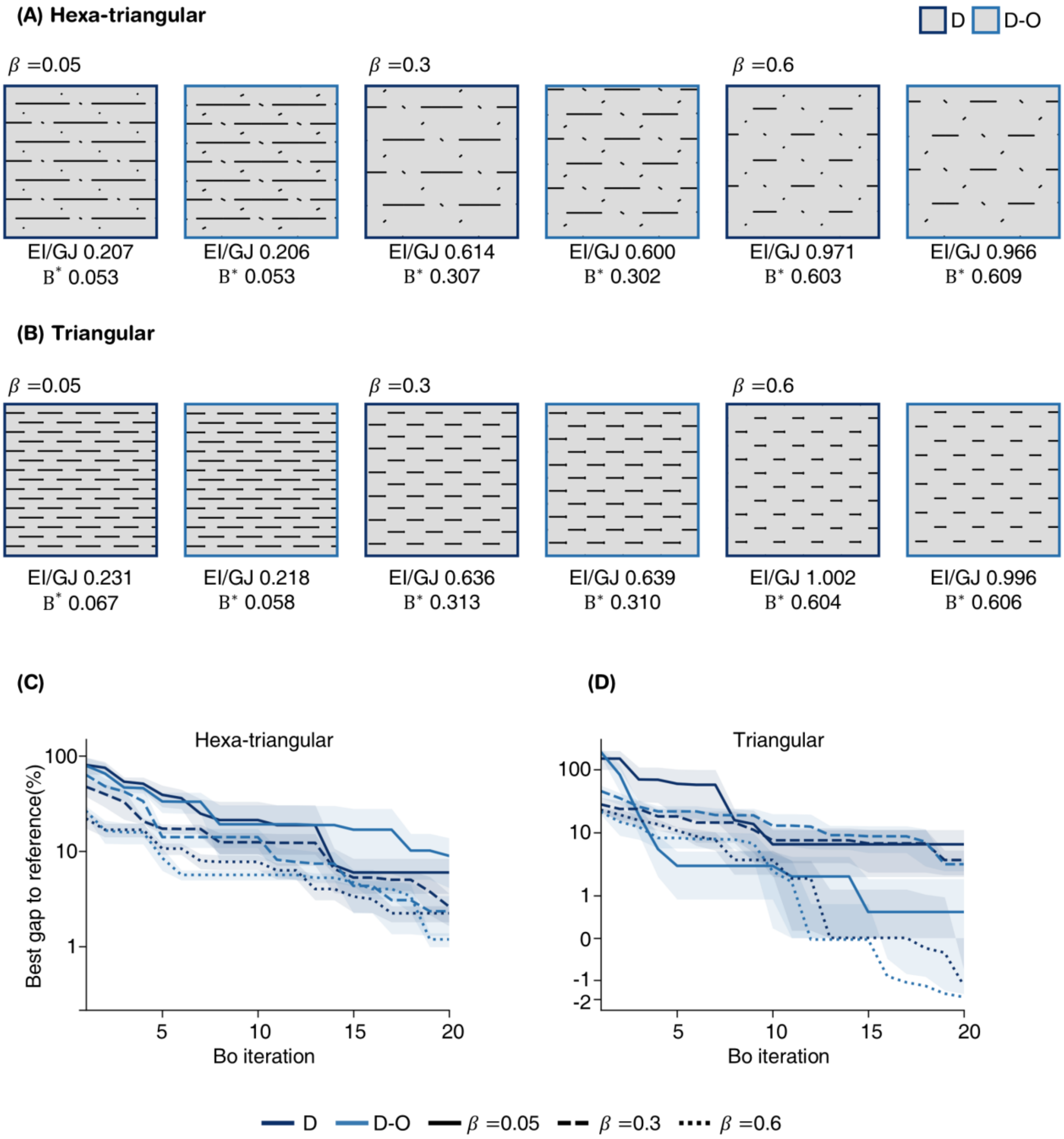

**Figure 4.** Patterned tube optimization results obtained using D and D-O. (A) Representative optimized Hexa-triangular slit patterns and (B) representative optimized Triangular slit patterns at $\beta = 0.05$, 0.30 and 0.60 (unfolded view; frame color, D or D-O; values below each panel, EI/GJ and $B^*$). Representative designs are taken from runs with near-median final gaps. (C, D) Mean gap versus BO iteration for the Hexa-triangular (C) and Triangular (D) patterns (four initial designs; shading, $\pm 1$ standard error; line style, $\beta$).

## 3.2. Effects of kernel selection and prior-informed TRIO on optimization performance

This section compares the effects of kernel selection and priors on BO performance in two steps. **Section 3.2.1** first compares the three single kernels with MLE and TRIO (B) to assess the risk of selecting a single kernel in advance and the effect of the kernel ensemble. **Section 3.2.2** then compares D and D-O, which add the LLM-elicited priors to TRIO, with B and the single kernels to analyze how the early convergence speed and the final objective gap change.

### 3.2.1. Single-kernel models versus TRIO

We compared the three single kernels with MLE (A, A-M32, and A-iso) with TRIO (B) under the same conditions. The best single kernel was A-M32 in six of the nine conditions and A in two, with A and A-M32 tied at $\tau = 0.90$ (0.99%), whereas A-M32 performed worst at Triangular $\beta = 0.05$ (**Table 3**). The difference in final gap between the best and worst single kernels also varied widely across conditions, from 0.15 pp for the truss at $\tau = 0.80$ to 15.24 pp at Hexa-triangular $\beta = 0.05$ (**Table 3**). Fixing a single kernel before the analysis therefore makes the outcome strongly dependent on that choice. The purpose of TRIO is not to always outperform the best single kernel identified post hoc but to reduce the risk of having to select a kernel in advance.

For the truss, the mean gap of B after five iterations was 9.23%, lower than those of the three single kernels (10.78–13.91%; **Table 4**). After the final 40 iterations, the differences among B (0.98%), A (0.98%), and A-M32 (0.94%) became small, but B maintained a lower gap than the isotropic kernel A-iso (1.28%). The benefit of TRIO can therefore be separated into accelerated convergence in the early stage and the avoidance of an inappropriate single-kernel choice in the final stage.

**Table 4.** Mean best-feasible objective gap (%) pooled over conditions vs. BO iterations, and number of feasible BO evaluations (truss: 3 $\tau$ × 20 initial designs = 60 runs per setting; tube: 6 conditions × 4 initial designs = 24 runs per setting).

| | **Truss** | | | | | **Tube** | | | |
|---|---|---|---|---|---|---|---|---|---|
| **Setting** | **it 5** | **it 10** | **it 20** | **it 40** | **Feasible Evals (/2,400)** | **it 5** | **it 10** | **it 20** | **Feasible evals (/480)** |
| A | 13.91 | 5.87 | 2.04 | 0.98 | 1188 | 36.73 | 14.18 | 2.81 | 300 |
| A-M32 | 12.98 | 5.49 | 1.81 | 0.94 | 1164 | 30.82 | 13.13 | 3.94 | 296 |
| A-iso | 10.78 | 5.91 | 2.33 | 1.28 | 902 | 23.33 | 15.44 | 7.04 | 316 |
| B | 9.23 | 4.22 | 1.75 | 0.98 | 1011 | 33.68 | 12.51 | 4.22 | 288 |
| C | 9.15 | 3.76 | 1.58 | 0.92 | 978 | 36.75 | 13.49 | 4.00 | 277 |
| C-O | 8.67 | 3.61 | 1.63 | 0.84 | 1040 | 28.81 | 18.27 | 4.15 | 282 |
| D | 5.87 | 2.75 | 1.53 | 0.91 | 992 | 25.87 | 9.89 | 3.32 | 299 |
| D-O | 7.70 | 3.02 | 1.52 | 0.86 | 960 | 14.81 | 9.56 | 2.41 | 300 |

For the tubes, the mean gap of B after five iterations was lower only than that of A among the three single kernels, but after ten iterations it was lower than those of all three single kernels (12.51% vs. 13.13–15.44%; **Table 4**). The final performance depended on the pattern and constraint level (**Table 3**). At Triangular $\beta = 0.05$ and 0.60, B showed lower gaps than all three single kernels. In contrast, at Hexa-triangular $\beta = 0.30$, the final gap of B was 6.03%, higher than those of all three single kernels. These results show that combining multiple kernels alone cannot secure the optimal kernel configuration for every structural response and constraint.

In summary, combining multiple kernels performed better than the worst single-kernel choice in most cases but did not match the best single kernel in every condition. The next section analyzes the effect of adding MAP estimation with the LLM-elicited priors.

### 3.2.2. Single-kernel models versus prior-informed TRIO

When D and D-O, which incorporate the LLM-elicited priors, are compared with TRIO without priors (B), the truss curves diverge from the first iteration, as shown in **Fig. 5(A)**. Among the four settings shown, the single kernel A had the largest gap throughout the first ten iterations, and B was lower than A at every iteration up to the twentieth. D maintained the lowest gap among the four settings from the first to the tenth iteration, and its difference from B was largest at the third iteration (14.25% for B vs. 9.17% for D; −5.08 pp). D-O had gaps similar to those of B up to the second iteration but fell below B from the third iteration onward. The difference is clearer in terms of the number of evaluations needed to reach the same gap: D reached the mean gap that B attained after five iterations (9.23%) within three iterations and D-O within four, saving two analyses and one analysis, respectively.

After the final 40 iterations, the mean gaps of D and D-O (0.91% and 0.86%) remained lower than that of B (0.98%; **Table 4**). In particular, D-O recorded lower mean gaps than A-M32, the best single kernel under the same conditions, at all three levels $\tau = 0.90$, 0.80, and 0.75 (0.93% vs. 0.99%, 0.75% vs. 0.88%, and 0.90% vs. 0.95%; **Table 3**). The settings with the LLM-elicited priors therefore accelerated early exploration while maintaining lower mean final gaps than both B and the best single kernel.

The early gain from the LLM-elicited priors was not specific to the three-kernel ensemble. In the truss settings with the two-kernel ensemble that omits the iso-M52 kernel, the LLM-elicited priors again reduced the early gap: after five iterations, the mean gap was 6.32 pp lower for D-DUO and 4.99 pp lower for D-O-DUO than for B-DUO (**Section S6.5, SI**). The same held for a single kernel: adding the LLM-elicited priors to A lowered the mean gap after five iterations by 6.62 pp with priors on both GPs (Ad) and by 4.47 pp with priors on the objective GP only (Ad-O) (Section S6.6, SI).

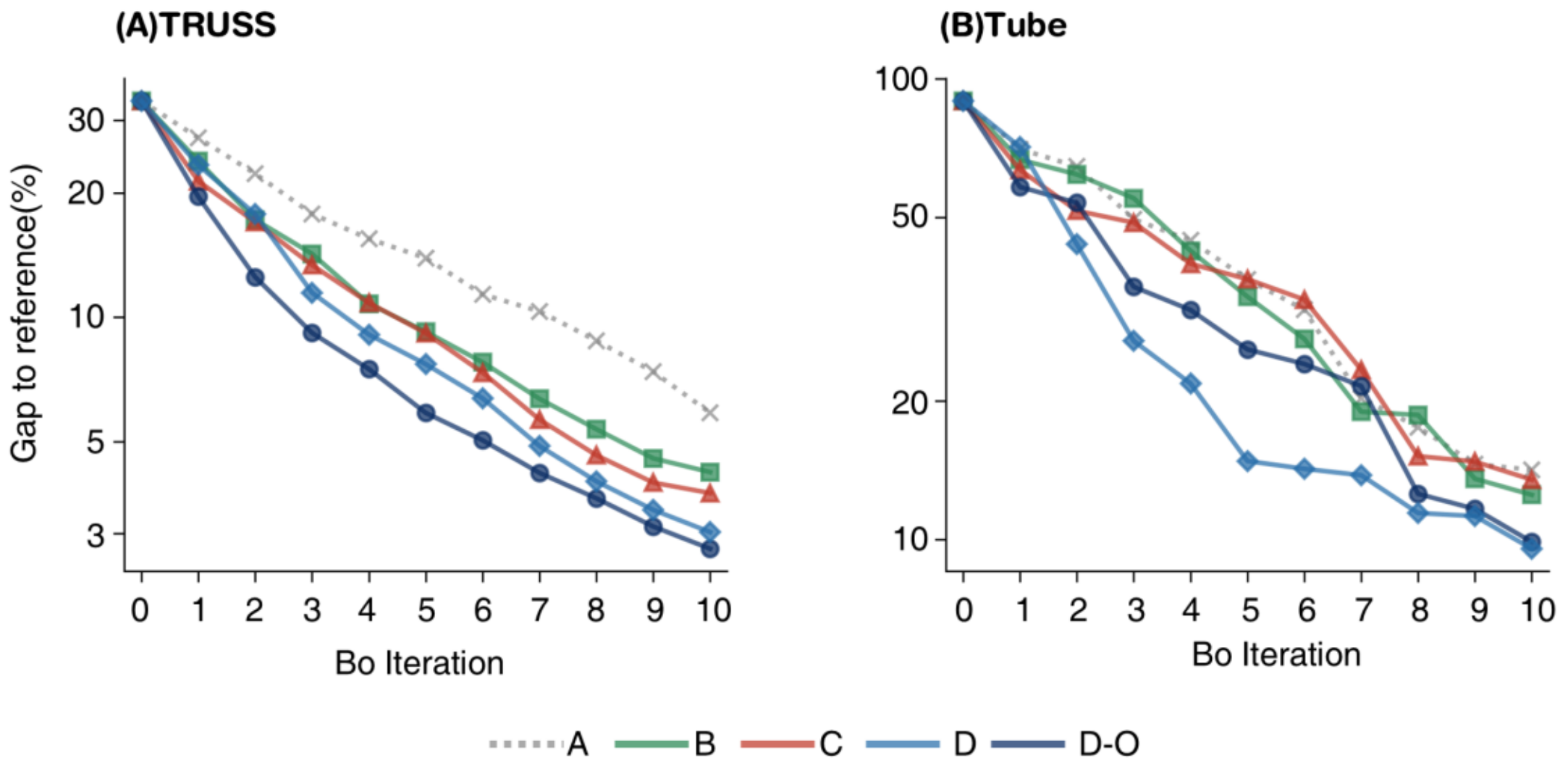

**Figure 5.** Early convergence of the best-feasible objective gap over the first ten BO iterations for the single-kernel baseline A, TRIO without a prior (B) and the LLM-informed settings D and D-O: (A) truss (60 runs pooled over $\tau$) and (B) tube (24 runs pooled over pattern and $\beta$). Lines denote means over runs.

For the tubes, the curves of A and B stayed within about 6 pp of each other, with A lower only at the third and eighth iterations, whereas D-O maintained the lowest gap among the four settings from the second to the tenth iteration (**Fig. 5(B)**). After five iterations, the mean gap was 33.68% for B and 14.81% for D-O, less than half that of B, and after ten iterations D-O (9.56%) and D (9.89%) remained lower than A (14.18%) and B (12.51%) (**Table 4**). Because the variation across initial designs is large for the tubes, the statistical evidence for differences at individual iterations is weaker than for the truss (**Section 3.3.1**).

After the final 20 iterations, the mean gap of D-O (2.41%) was the lowest among the eight settings and 1.81 pp lower than that of B (**Table 4**). By condition, only at Hexa-triangular $\beta = 0.05$ was D (6.00%) lower than D-O (8.99%), and it was also lower than B (14.75%) and the best single kernel A-M32 (7.33%). In all other conditions, D-O showed lower final gaps than D (**Table 3**).

**Table 5** compares B, D, and D-O pairwise with the best single kernel selected post hoc for each condition and time point (iteration 5 and final). Because this baseline is a post hoc reference that is unavailable in practice, where the suitable kernel is not known in advance, performing on par with it means achieving performance close to the best choice without selecting a kernel beforehand. B, without priors, had a lower gap than the best single kernel only at iteration 5 for the truss (−1.48 pp) and fell short of it for the tubes at both time points (+13.49 pp and +1.78 pp). In contrast, D-O recorded lower mean gaps than the best single kernel at both time points in both problems (truss: −3.00 pp at iteration 5 and −0.08 pp at the final iteration; tube: −5.38 pp and −0.03 pp). D showed the largest early improvement for the truss (−4.83 pp at iteration 5) but higher gaps than the best single kernel for the tubes (+5.68 pp at iteration 5 and +0.88 pp at the final iteration); the cause is discussed in **Section 4.2**.

**Table 5.** Paired difference in objective gap (percentage points) between each TRIO setting (B, D and D-O) and the single-kernel baseline with the lowest mean gap in the same condition and at the same iteration (post hoc choice). Final = after 40 (truss) or 20 (tube) iterations. Negative favors the TRIO setting. Wins = pairs in which the TRIO setting had the smaller gap; p = Wilcoxon signed-rank, unadjusted.

| Problem (pairs) | Setting | Δ it 5 | Wins | p | Δ final | Wins | p |
|---|---|---|---|---|---|---|---|
| **Truss (60)** | B | −1.48 | 39/60 | 0.022 | +0.04 | 28/60 | 0.39 |
| | D | −4.83 | 45/60 | $<0.001$ | −0.03 | 33/60 | 0.56 |
| | D-O | −3.00 | 41/60 | 0.002 | −0.08 | 41/60 | 0.016 |
| **Tube (24)** | B | +13.49 | 9/24 | 0.089 | +1.78 | 7/24 | 0.053 |
| | D | +5.68 | 11/24 | 0.98 | +0.88 | 9/24 | 0.33 |
| | D-O | −5.38 | 13/24 | 0.18 | −0.03 | 14/24 | 0.73 |

In summary, D and D-O with the LLM-elicited priors not only substantially accelerated early exploration but also achieved lower mean final gaps than B without priors in both problems. In particular, D-O reached final gaps similar to or lower than those of the best single kernel selected post hoc in both problems and recorded the lowest final gap among the eight settings for the tubes. The LLM-elicited priors thus substantially improved exploration efficiency in the data-scarce early stage without compromising final performance. The next section analyzes which information in the priors gives rise to this improvement.

## 3.3. Contribution of LLM-elicited length-scale priors

This section examines, in turn, where the gain from the LLM-elicited priors comes from: the source of the prior (generic vs. LLM; **Section 3.3.1**), the overall length-scale magnitude (**Section 3.3.2**), the variable-specific assignment (**Section 3.3.3**), and the alternative of marginalizing hyperparameter uncertainty instead of using an informative prior (**Section 3.3.4**).

### 3.3.1. Generic versus LLM-elicited priors

To determine whether the effect of the LLM-elicited priors is distinct from that of MAP regularization itself, we compared C and C-O, which use the generic prior, with D and D-O, which use the LLM-elicited priors. C→D changes the prior source of both GPs, whereas C-O→D-O changes that of the objective GP only. Because only the prior source changes, these differences can be attributed to the length-scale information provided by the LLM.

For the truss, the LLM-elicited priors clearly reduced the early gap compared with the generic prior. After five iterations, the mean gap decreased by 3.28 pp, from 9.15% for C to 5.87% for D (**Table 6**). At the final iteration, the mean gap of D (0.91%) was about the same as that of C (0.92%); the LLM-elicited priors thus allowed the same gap to be reached with fewer evaluations without degrading final performance.

The direction was the same for the tubes. After five iterations, the mean gap decreased from 36.75% for C to 25.87% for D and from 28.81% for C-O to 14.81% for D-O, but the statistical evidence was weak owing to the large variation across initial designs (**Table 6**).

The effect of the GP to which the LLM-elicited priors were applied differed between the problems. For the truss, the improvement from C-O to D-O, which applies the priors to the objective GP only, was small after five iterations (0.97 pp), and D, which applies them to both GPs, was 1.83 pp lower than D-O. The early gain for the truss therefore appeared when the prior was also applied to the constraint GP. Conversely, for the tubes, the mean gap of D-O after five iterations was 11.06 pp lower than that of D (**Table 6**). Where to apply the priors is discussed in **Section 4.2**.

**Table 6.** Paired contrasts for prior source and allocation (Δ gap, percentage points, second minus first). Negative favors the second setting. p = Wilcoxon signed-rank; Holm-adjusted within problem × iteration for the primary contrasts (C→D, C-O→D-O, C→C-O); D→D-O and B→D-O unadjusted (—).

| Problem (pairs) | Contrast | it 5 | Wins,<br>p (Holm) | it 10 | Wins,<br>p (Holm) | final | Wins,<br>p (Holm) |
| --- | --- | --- | --- | --- | --- | --- | --- |
| Truss (60) | C → D | −3.28 | 44/60,<br><0.001 (0.0003) | −1.00 | 35/60,<br>0.015 (0.046) | −0.01 | 31/60,<br>0.89 (1.0) |
| | C-O → D-O | −0.97 | 34/60,<br>0.18 (0.35) | −0.59 | 31/60,<br>0.56 (0.77) | +0.02 | 33/60,<br>0.54 (1.0) |
| | C → C-O | −0.48 | 32/60,<br>0.64 (0.64) | −0.14 | 31/60,<br>0.39 (0.77) | −0.08 | 31/60,<br>0.14 (0.42) |
| | D → D-O | +1.83 | 20/60,<br>0.006 (—) | +0.27 | 28/60,<br>0.38 (—) | −0.05 | 39/60,<br>0.059 (—) |
| | B → D-O | −1.53 | 32/60,<br>0.13 (—) | −1.20 | 38/60,<br>0.001 (—) | −0.12 | 37/60,<br>0.018 (—) |
| Tube (24) | C → D | −10.88 | 12/24,<br>0.68 (1.0) | −3.60 | 13/24,<br>0.39 (0.39) | −0.69 | 14/24,<br>0.58 (1.0) |
| | C-O → D-O | −14.00 | 13/24,<br>0.11 (0.32) | −8.71 | 14/24,<br>0.079 (0.24) | −1.75 | 18/24,<br>0.10 (0.30) |
| | C → C-O | −7.94 | 12/24,<br>0.72 (1.0) | +4.78 | 10/24,<br>0.11 (0.24) | +0.15 | 11/24,<br>0.75 (1.0) |
| | D → D-O | −11.06 | 15/24,<br>0.031 (—) | −0.33 | 16/24,<br>0.57 (—) | −0.91 | 17/24,<br>0.060 (—) |
| | B → D-O | −18.87 | 14/24,<br>0.033 (—) | −2.95 | 12/24,<br>0.83 (—) | −1.81 | 17/24,<br>0.021 (—) |

In summary, under the same TRIO configuration and MAP estimation, replacing the generic prior with the LLM-elicited priors significantly reduced the early gap for the truss while keeping the final gap at the same level. For the tubes, the mean early and final gaps also decreased, but not significantly (**Table 6**). These results suggest that the gain from the LLM-elicited priors stems not from regularizing the length-scales with a prior per se but from the structural-mechanics information contained in the priors. However, because the LLM-elicited priors differ from the generic prior in both the overall length-scale magnitude and the variable-specific assignment, the contributions of these two components are separated using the controls in **Sections 3.3.2–3.3.3**. As specified in **Section 2.5.2**, the tube controls are compared against the setting with the lower final mean gap in these results, namely D-O in five conditions and D at Hexa-triangular $\beta = 0.05$ (**Table 3**).

### 3.3.2. Magnitude-matched generic priors versus LLM-elicited priors

To determine whether the effect of the LLM-elicited priors stems solely from the overall magnitude of the length-scale centers, we used magnitude-matched controls. These controls apply the geometric mean of the LLM centers for each response uniformly to all axes, thereby removing the differences between axes. Their settings and values are given in **Section S5, SI**.

For the truss, the magnitude-matched Cm showed higher gaps than D in the early stage (**Fig. 6(A)**). After five iterations, the mean gaps were 9.15% for C, 7.12% for Cm, and 5.87% for D; matching the magnitude alone partially reduced the early gap but did not reach the level of the LLM-elicited priors. At the final iteration, the mean gap of D (0.91%) was also slightly lower than that of Cm (0.94%) (**Tables S21 and S22, SI**).

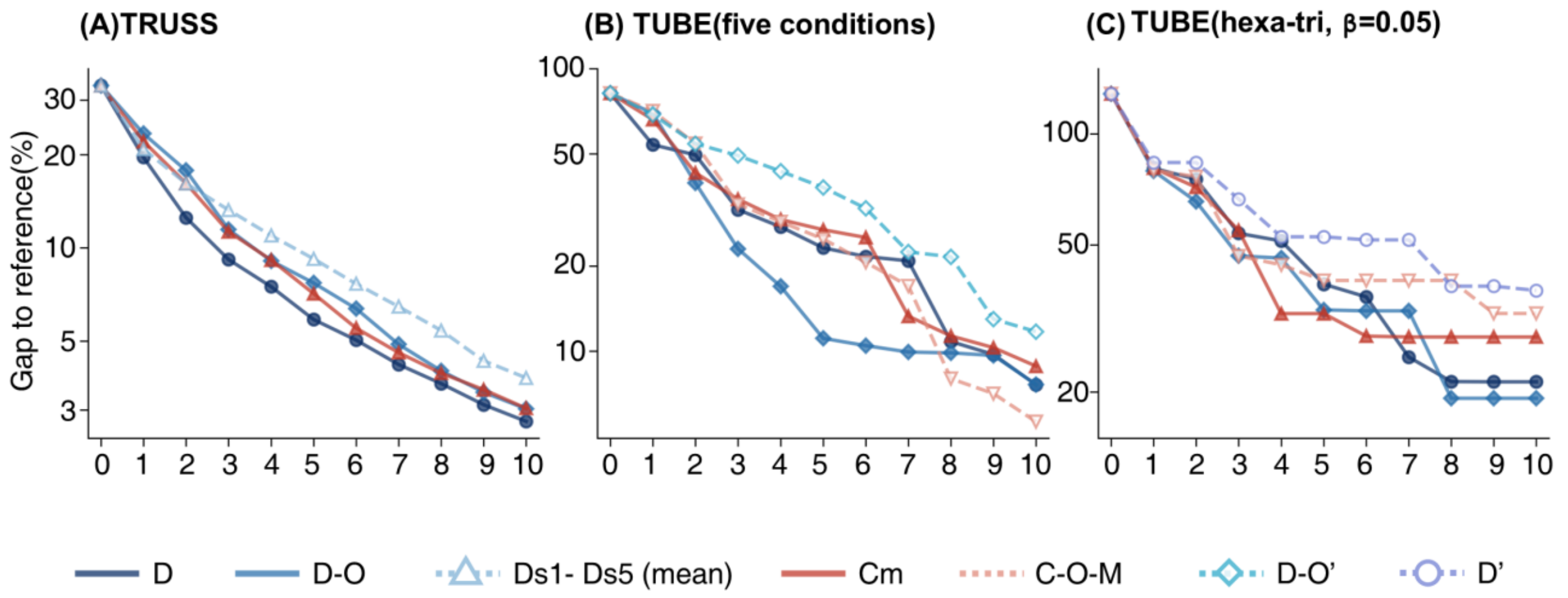

**Figure 6.** Early convergence of the prior controls. (A) Truss (60 runs): generic (C), magnitude-matched (Cm), LLM-elicited (D, D-O) and axis-permuted LLM priors (mean of Ds1–Ds5). (B) Tube, the five conditions with D-O as the reference setting (20 runs): C-O, magnitude-matched C-O-M, LLM-elicited D-O and the axis-reversed D-O′. (C) Hexa-triangular $\beta = 0.05$ (4 runs): magnitude-matched Cm, LLM-elicited D and the axis-reversed D′. Lines denote means over runs.

For the tubes, following the reference settings of **Section 2.5.2**, we compared C-O-M with D-O in five conditions and Cm with D at Hexa-triangular $\beta = 0.05$. In the five conditions, C-O-M showed higher gaps than D-O up to the seventh iteration (**Fig. 6(B)**), and the final mean gap of D-O (1.09%) was also lower than that of C-O-M (1.25%) (**Tables S23 and S24, SI**). At Hexa-triangular $\beta = 0.05$, D also showed lower gaps than Cm both after ten iterations (21.32% vs. 28.19%) and at the final iteration (6.00% vs. 6.20%) (**Table S25, SI**).

Matching the length-scales to the overall magnitude suggested by the LLM thus reduced the mean gap relative to the generic prior. For the truss, the reduction appeared from the fifth iteration (9.15%→7.12%); for the five tube conditions, there was little difference after five iterations (25.85%→24.96%), but the gap decreased after ten iterations (14.62%→5.62%; **Tables S21 and S23, SI**). However, after five iterations, the mean gaps of the magnitude-matched controls (Cm and C-O-M) were higher than those of the LLM-elicited priors (D and D-O) in both problems (truss: 7.12% vs. 5.87%; tube: 24.96% vs. 11.10%), and the final mean gaps were also slightly lower with the LLM-elicited priors in both problems. Expressed as the fraction of the five-iteration gap reduction from the generic to the LLM-elicited prior that magnitude matching alone recovers, this corresponds to about 62% for the truss ($(9.15 - 7.12)/(9.15 - 5.87)$) but only about 6% for the five tube conditions ($(25.85 - 24.96)/(25.85 - 11.10)$). The ordering was not the same at all stages, however. For the truss, Cm remained above D at every reported iteration (**Table S21, SI**), whereas for the tubes, C-O-M showed lower pooled mean gaps than D-O after ten (5.62% vs. 7.62%) and fifteen iterations (2.63% vs. 3.68%), and was lower in four of the five conditions after ten iterations, before D-O again became lower at the final iteration (**Table S23, SI**). The overall length-scale magnitude thus explains a problem- and stage-dependent part of the gain from the LLM-elicited priors but does not reproduce all of it; whether the remainder stems from the variable-specific assignment is examined in the next section.

### 3.3.3. Effect of variable-specific length-scale information

To assess the importance of the variable-specific assignment itself, we analyzed axis-permuted controls that keep the set of prior centers and widths unchanged but alter the design variables to which they are assigned. These controls are diagnostic experiments that isolate the effect of the mechanics-based assignment while preserving the overall magnitude of the priors (**Section S5, SI**).

For the truss, the mean curves of most of the permuted variants lay above those of D, D-O, and Cm from the third iteration onward (**Fig. 6(A)**). After five iterations, the mean gap of the five permutations (9.22%) was 3.35 pp higher than that of the original assignment D (5.87%), and all five permutations had higher mean gaps than D, with the difference significant for four of them after Holm adjustment. The early performance of the permuted variants was nearly identical to that of the generic prior C (9.15%) and 2.10 pp worse than that of the magnitude-matched Cm (7.12%) (**Tables S21 and S22, SI**). On average, incorrect assignment was therefore more detrimental than having no axis-specific differences at all. This difference vanished at the final iteration.

For the tubes, reversing the axis order also substantially degraded performance. In the five conditions, D-O′ showed the highest gap among the compared settings from the third to at least the fifth iteration (**Fig. 6(B)**); after five iterations, the mean gap was 11.10% for D-O and 38.00% for D-O′, and D-O′ remained above D-O at every reported iteration. The final mean gap of D-O′ (3.53%) was also higher than that of D-O (1.09%) (**Tables S23 and S24, SI**). At Hexa-triangular $\beta = 0.05$, D′ likewise showed the highest gap from the second iteration onward (**Fig. 6(C)**), and D with the original assignment outperformed it both after five iterations (39.17% vs. 52.63%) and at the final iteration (6.00% vs. 15.92%). These results suggest that the LLM-elicited priors provide not merely a numerical range but information linking specific design variables to response sensitivity. However, because the permutation controls are post hoc analyses and the tubes have only four initial designs per condition, these results should be distinguished from independent experiments that directly demonstrate the physical validity of the priors.

Overall, the gain from the LLM-elicited priors was most evident in the early convergence stage, and in the final stage the settings with the LLM-elicited priors also showed mean gaps equal to or lower than those of the magnitude-matched and permutation controls in most comparisons. Taken together, the results of the three controls indicate that the gain from the LLM-elicited priors arises from providing both an appropriate length-scale magnitude and a variable-specific assignment of the length-scales; when the two components acted together, early exploration was generally fastest and final performance was comparable to or better than that of the controls.

### 3.3.4. Marginalization versus an informative prior

The three preceding comparisons varied the source, magnitude, and assignment of the prior. The remaining question is whether the same early gain can be obtained simply by marginalizing hyperparameter uncertainty without an informative prior. To examine this, we added FB for the truss that marginalizes the hyperparameters with NUTS under the generic prior. FB showed a mean gap 6.44 pp higher than that of D after five iterations and did not reproduce the early gain of the LLM-elicited priors (Holm-adjusted $p < 0.001$).

Because FB uses a single ARD Matérn-5/2 kernel, we also included a baseline (Ab) that estimates the same kernel with the same prior by MAP, to distinguish whether this inferiority is due to the estimation method or to the kernel configuration. FB was 3.09 pp higher than Ab on average after five iterations, but the difference was not significant after Holm correction (Holm-adjusted $p = 0.089$), and Ab and C, which uses TRIO, did not differ at any time point (Holm-adjusted $p \geq 0.35$). The inferiority of FB thus appears to be related to the estimation method rather than to the kernel configuration, although the statistical evidence from the direct comparison that changes only the estimation method is weak. This difference was confined to the early stage, and FB and Ab were indistinguishable from the tenth iteration onward. Detailed settings, statistical results, and computational costs are given in **Section S6, SI**.

# 4. Discussion

## 4.1. Why LLM-elicited priors help: stabilization and variable ordering

The LLM-elicited priors suppress extreme length-scale estimates when data are scarce, thereby stabilizing the early GP predictions and the ranking given by the acquisition function. With few data, MLE may estimate some ARD length-scales at very large values, effectively ignoring the variation of the response along the corresponding design variables. Indeed, in the ARD Matérn-5/2 member of B, which uses MLE, several length-scales remained at the upper search bound ($10^3$) up to iteration 5 for the objective GP and up to iteration 10 for the constraint GP, whereas the length-scales of D stayed near the LLM centers from the outset (Section S7.1, Table S33, SI). Owing to this stabilization, the difference is most evident in the first 5–10 iterations and diminishes as data accumulate (**Fig. 5**). SKIP-BO is therefore expected to be particularly useful for expensive analysis problems in which sufficient initial data are difficult to obtain.

Beyond stabilization, the LLM-elicited priors also carried information on the relative ordering of the design variables, most clearly for the truss. A length-scale does not represent variable importance itself but how quickly the response changes along each axis; nevertheless, the relative order of the length-scales corresponds to the order of the response sensitivity to each design variable. For the truss, the order of the design variables given by the prior centers almost coincided with that of the MLE length-scales fitted post hoc to all evaluation data (Spearman correlation: +0.99 for the objective and +0.95 for the constraint), and the rank correlations with the model-independent Sobol total-effect indices [52] were +0.81 for the objective and +0.88 for the constraint. These post hoc results were neither provided to the LLM nor used to calibrate the priors. For example, the LLM assigned the shortest length-scale to A8, which dominates the objective, and the longest length-scales to A1 and A4, which contribute little. In contrast, the absolute magnitudes were about 3.5 times shorter than the post hoc MLE values for the objective and about 2.0 times shorter for the constraint. For the tubes, the rank correlations for the constraint response were positive for both patterns (+0.63 for Triangular and +0.95 for Hexa-triangular). For the objective, the rank correlation varied with pattern and subsample (+0.74 for Hexa-triangular and −0.20 for Triangular; **Tables S34–S36, SI**). However, for Triangular, the axis-reversed prior (D-O′), whose ranking is closer to that of the post hoc MLE, yielded larger gaps after five iterations in all three conditions (**Table S23, SI**). The ranking of the post hoc MLE, which is fitted to data near the optimum, may therefore not coincide with the ranking that is useful for early exploration.

The control experiments indicate that the early improvement results from the overall magnitude of the priors and the relative ordering of the variables acting together; in the magnitude-matched and axis-permuted controls, neither component alone fully explained the improvement. However, the relative contributions of the two components differed by problem and stage. After five iterations, magnitude matching (C→Cm) had the larger effect for the truss, whereas assignment (C-O-M→D-O) had the larger effect in the five tube conditions; after ten iterations, however, magnitude matching had the larger effect for the tubes as well (**Tables S22, S24, SI**). Consistent with this, the pooled mean gap over the five tube conditions was temporarily lower for C-O-M than for D-O after ten and fifteen iterations, before D-O again became lower at the final iteration (**Section 3.3.2; Table S23, SI**). Because some contrasts showed small differences or weak statistical evidence, these results should not be overinterpreted as evidence that the LLM recovered the exact physical sensitivities.

## 4.2. The recommended default configuration: the objective GP

Whether a prior on the constraint GP is beneficial depends on the problem, but placing a prior on the objective GP only (D-O) incurred the smaller loss when it was the less favorable choice. For the truss, D, which places priors on both GPs, was advantageous in early exploration (1.83 pp lower than D-O after five iterations), but the difference was not significant after ten iterations ($p = 0.38$), and D-O reached a slightly lower final gap (0.86% vs. 0.91%; $p = 0.059$, **Table 6**), whereas for the tubes, D-O was 11.06 pp lower than D after five iterations (Table 6) and achieved lower final gaps in five of the six conditions (**Table 3**). This difference may arise because the constraint-GP prior changes the early probability of feasibility and thereby the acquisition function near the constraint boundary. The difference was largest for Triangular $\beta = 0.05$, in which the optimal design lies on the constraint boundary on the thin-hinge side. In this condition, D remained at large gaps until about the seventh iteration, whereas D-O reduced the gap to 2.98% within five iterations (**Fig. 4(D)**). Conversely, for Hexa-triangular $\beta = 0.05$, in which the ranking of the constraint prior agreed with the data (median +0.95; **Section S7.2, SI**), D reached lower gaps after about 13 iterations (**Fig. 4(C)**). However, for $\beta = 0.30$ and 0.60 of the same pattern, in which the ranking also agreed well, D-O achieved lower final gaps (2.35% vs. 2.64% and 1.19% vs. 2.24%; **Table 3**). A prior on the constraint GP was thus not consistently advantageous over a prior on the objective GP only, even when it matched the sensitivity of the actual constraint response. We therefore recommend placing a prior on the objective GP only, particularly when the mechanics of the constraint are less intuitive than those of the objective.

## 4.3. Relation to kernel ensembles and marginalization

The kernel ensemble and the length-scale prior address different risks: the ensemble reduces the risk of selecting a poorly suited kernel form in advance, whereas the prior stabilizes the length-scale estimation within each kernel. Which of the two matters more therefore depends on the problem. In the truss, where the kernel-form risk is small, the two largely overlapped. Adding only a generic prior to a single kernel yielded an early improvement of the same size as applying the generic prior to TRIO (mean change after five iterations: −4.69 pp for A→Ab and −4.76 pp for A→C), and expanding to three kernels under the same prior yielded no additional gain (Ab→C, not significant at any iteration). Hence, in the truss, the ensemble and the generic prior mitigated the consequences of the same problem, the unstable early MLE length-scales, through different routes: the ensemble by averaging over members that include the more stable iso-M52 (removing iso-M52 raised the five-iteration gap from 9.23% to 12.66%; **Table S29, SI**), and the prior by regularizing the length-scales directly. Only the LLM-elicited priors went beyond this level. Fully Bayesian marginalization of the length-scales, tested on the truss only, likewise did not reproduce this early gain; this is an auxiliary check of an alternative explanation and does not imply that fully Bayesian inference is inferior in general (**Section S6, SI**). The LLM-elicited priors also reduced the early gap in the truss when

iso-M52 was removed from the ensemble and when they were applied to a single ARD-M52 kernel (Section 3.2.2), indicating that their contribution is not specific to TRIO.

In problems with a large kernel-form risk, by contrast, the ensemble helped avoid the worst kernel choice in most conditions but could not replace the best single kernel. For the tubes, where the final gaps among the single kernels differed by up to 15 pp, B showed gaps 13.49 pp higher after five iterations and 1.78 pp higher at the final iteration than the best single kernel (**Table 5**; $p = 0.089$ and 0.053).

## 4.4. Practical use, limitations, and future work

Because the priors are elicited and frozen in advance for each structural problem or pattern, they can be reused across multiple initial designs and constraint levels of the same problem. Obtaining one prior took about 25–40 min in total for the three elicitation runs, and the run-to-run variation of the axis-wise centers was smaller than the prior width (**Tables S6, S38, SI**). The return on this cost is a reduction in the number of analyses. For the truss, D reached in three iterations the gap that B reached in five (**Section 3.2.2**), and for the tubes, which require shell FE analyses, D-O reduced the mean gap after five iterations to less than half that of B (14.81% vs. 33.68%; **Table 4**). Such a reduction translates directly into cost savings in FE-based design, in which a single analysis takes several minutes or more. Although the GP ensemble incurs a higher surrogate-modeling cost than a single GP, the benefit of fewer analyses is greater in problems whose computational cost is dominated by FE analysis; conversely, for problems with very fast analyses, such as the truss, the computational cost of BO itself must also be considered. A single-prompt procedure examined post hoc also yielded priors within $\sigma$ of the multi-role priors on every axis. After five iterations, its gaps to the reference were slightly larger than those of the multi-role priors on both the truss and the Triangular tube, but neither difference was significant (Tables S9 and S11, SI); on the truss with priors on both GPs, its final gap was slightly lower (0.81% vs. 0.91%; Section S2.6, SI). This suggests that the multi-role structure is not essential.

This study has the following limitations. First, only one LLM was used for prior elicitation, so reproducibility with other LLMs was not examined. Second, the tube problem has low statistical power with four initial designs per condition, and in two conditions the literature reference design did not satisfy the constraint in our FE model, which limits the interpretation of the relative gap. Third, both problems are low-dimensional with at most eight design variables, and the LLM was given the names and physical meanings of the design variables; the same effect therefore cannot be expected for high-dimensional problems or for problems in which the meaning of the variables is unclear. Fourth, the magnitude-matched and axis-permuted controls are post hoc analyses that explain the role of the information in an exploratory manner, and they do not form a full factorial design. In particular, the contribution of the LLM-elicited priors apart from the three-kernel ensemble was checked only for the truss, with a two-kernel ensemble and with a single ARD-M52 kernel.

Future work should verify reproducibility and computational cost across a wider range of structures, initial analysis budgets, and LLMs. In particular, a study with a broader set of kernels, including other single kernels combined with the LLM-elicited priors and such combinations on the tube problem, and experiments on more complex, higher-dimensional structural problems are needed to establish the generality of SKIP-BO.

## 5. Conclusions

In this study, we proposed SKIP-BO, a constrained BO framework for costly structural design that separates the problem of configuring GP models at the data-scarce early stage into two levels, the kernel form and the length-scales, and addresses them with an acquisition-level kernel ensemble, TRIO, and MAP estimation of the length-scales with priors that an LLM elicits from mechanics information. The LLM was given no analysis results, and the priors were frozen before optimization. From the results for a 25-bar space truss and auxetic slit tubes, we draw the following conclusions. First, adding the LLM-elicited priors substantially improved search efficiency in the first 5–10 iterations (mean gap after five iterations: 9.23% (B) → 5.87% (D) for the truss and 33.68% (B) → 14.81% (D-O) for the tubes), yielded lower gaps than TRIO without priors in the final stage, and D-O reached gaps equal to or lower than those of the best single kernel selected post hoc. For the truss, this early gain was not reproduced by marginalizing the hyperparameters. Second, magnitude-matched controls recovered about 62% of the five-iteration gain for the truss but only about 6% for the five tube conditions. Permuting the prior values across design variables substantially reduced the early gain. These results suggest that the LLM-elicited priors provide both an appropriate length-scale magnitude and the relative ordering of the response sensitivity to each design variable, and that the relative contributions of these two components may differ between problems. Third, placing the priors on the constraint GP was not consistently advantageous, even when they matched the sensitivity of the constraint response; placing them on the objective GP only (D-O) gave lower final gaps in five of the six tube conditions, and its early disadvantage on the truss (1.83 pp after five iterations) was smaller than that of D on the tubes (11.06 pp), making it the lower-risk default. Fourth, the best single kernel differed across conditions, and the role of TRIO depended on how much the single kernels differed: when they differed widely, as for the tubes, TRIO avoided the worst kernel choice in most conditions but did not consistently match the best single kernel; when they differed little, as for the truss, it overlapped with a generic length-scale prior in reducing the effect of unstable early length-scales. Reproducibility with other LLMs, extension to higher-dimensional problems, and the combination of the LLM-elicited priors with single kernels other than ARD-M52 and with single kernels on the tube problem remain for future work.

## Data and code availability

The code, frozen priors, LLM elicitation records, and optimization results of this study will be made publicly available upon journal publication.

**Supplementary Information**

# SKIP-BO: Structural knowledge-informed priors with a kernel ensemble for constrained Bayesian optimization

Jongwon Park[1], Inhyo Lee[1], Junseo Park[1], Sukheon Kang[1] and Seunghwa Ryu[1,2,3] *

**Affiliations**

[1]Department of Mechanical Engineering, Korea Advanced Institute of Science and Technology (KAIST), 291 Daehak-ro, Yuseong-gu, Daejeon 34141, Republic of Korea

[2]KAIST InnoCORE PRISM-AI Center, Korea Advanced Institute of Science and Technology (KAIST), Daejeon, 34141, Republic of Korea

[3]Department of AX, Korea Advanced Institute of Science and Technology (KAIST), 291 Daehak-ro, Yuseong-gu, Daejeon 34141, Republic of Korea

*Corresponding author: ryush@kaist.ac.kr

# S1. Correlation-adjusted constrained expected improvement

## S1.1 Definition

The covariance matrix of the joint predictive distribution for kernel member $m$ is defined as follows.

$$\boldsymbol{\Sigma}_m(\mathbf{x}; \hat{\rho}_t) = \begin{pmatrix} \sigma_{y,m}^2(\mathbf{x}) & \hat{\rho}_t \sigma_{y,m}(\mathbf{x}) \sigma_{c,m}(\mathbf{x}) \\ \hat{\rho}_t \sigma_{y,m}(\mathbf{x}) \sigma_{c,m}(\mathbf{x}) & \sigma_{c,m}^2(\mathbf{x}) \end{pmatrix} \tag{S1}$$

where $\sigma_{y,m}(\mathbf{x})$ and $\sigma_{c,m}(\mathbf{x})$ are the predictive standard deviations of the objective and constraint GPs, respectively.

At iteration $t$, let the minimum log objective value among the observed feasible designs be $y_t^*$. The correlation-adjusted acquisition function (correlation-adjusted cEI) used in this study is then defined as follows.

$$\alpha_m(\mathbf{x}; \hat{\rho}_t) = \mathbb{E}_{(Y_m, C_m) \sim \mathcal{N}_2(\boldsymbol{\mu}_m, \boldsymbol{\Sigma}_m(\hat{\rho}_t))} \left[ (y_t^* - Y_m)_+ \mathbb{1}\{C_m \geq \beta\} \right] \tag{S2}$$

where $Y_m$ and $C_m$ are the predictive random variables of the objective and constraint, respectively, and $\boldsymbol{\mu}_m$ is the vector of the predictive means of the two GPs. $(a)_+ = max(a, 0)$ denotes the positive-part function, and $\mathbb{1}\{C_m \geq \beta\}$ is an indicator function that returns 1 if the constraint is satisfied and 0 otherwise. The mean vector and covariance matrix in Eqs. (S1) and (S2) both depend on the candidate design $\mathbf{x}$, but this dependence is omitted for brevity. The expectation in the acquisition function is approximated using 4,096 antithetic Monte Carlo samples with common random numbers. When no feasible design has yet been observed and $y_t^*$ cannot be defined, the probability of feasibility is used as the acquisition function.

When multiple kernels are used, the $\alpha_m$ computed for each kernel are averaged with equal weights as in Eq. (5) of the main text.

This is not a multi-output GP that learns the two responses jointly, but an approximation that combines the marginal predictive distributions of the individual GPs through an empirical correlation coefficient.

## S1.2 Estimation of the empirical correlation

At each iteration, $\hat{\rho}_t$ is estimated as follows: the objective and constraint GPs with an ARD Matérn-5/2 kernel are fitted to the data observed so far using the hyperparameter estimator of the given setting, and the Pearson correlation coefficient of their leave-one-out standardized prediction residuals is computed. The estimate is truncated to $[-0.95, 0.95]$, and it would be set to 0 when fewer than eight observations are available. A single $\hat{\rho}_t$ is applied to all candidate designs and kernel members in the iteration.

## S1.3 Validation against the standard EI×PoF acquisition

We examined the effect of the correlation adjustment in two ways. First, for the A and D-O runs of the main study, we compared offline the candidates selected by the acquisition function with the actual $\hat{\rho}_t$ and by that with $\rho = 0$ (the independence assumption, identical to the standard EI×PoF), using the stored GP posteriors and the same candidate pool (**Table S1**). Second, we performed an ablation in which the entire optimization was rerun with $\rho = 0$ from the same initial designs and random seeds, for the truss (A and D-O; 3 $\tau$ × 20 initial designs) and the tubes (A; Hexa-triangular $\beta = 0.3$ and 0.6 × 4 initial designs) (**Table S2**).

**Table S1.** Offline comparison of the correlation-adjusted acquisition ($\rho_t$) with the independent acquisition ($\rho = 0$) on the stored posteriors of the main-study runs: median $|\rho_t|$ (IQR), fraction of iterations with the same argmax, mean Jaccard overlap of the top-10 candidates.

| Problem | Setting | Iterations (n) | median $\lvert\rho_t\rvert$ (IQR) | Same argmax | Top-10 Jaccard |
|---|---|---|---|---|---|
| Truss | A | 1–40 (2,400) | 0.36 (0.21–0.50) | 84 % | 0.80 |
| Truss | D-O | 1–40 (2,400) | 0.40 (0.25–0.53) | 72 % | 0.60 |
| Tube | A | 1–20 (480) | 0.30 (0.15–0.48) | 66 % | 0.65 |
| Tube | D-O | 1–20 (480) | 0.26 (0.14–0.43) | 55 % | 0.56 |

**Table S2.** BO ablation with $\rho = 0$ (same initial designs and seeds): paired difference $\Delta = \text{gap}(\rho = 0) - \text{gap}(\rho_t)$ in percentage points, reported as the median over pairs (with the number of pairs favoring $\rho = 0$); negative favors $\rho = 0$. Wilcoxon signed-rank, unadjusted.

| Problem | Setting | Pairs | Δ it 5 (ρ=0 better) | p | Δ it 10 | p | Δ final | p |
|---|---|---|---|---|---|---|---|---|
| Truss | A | 60 | −0.42 (32/60) | 0.16 | +0.23 (28/60) | 0.77 | +0.00 (30/60) | 0.59 |
| Truss | D-O | 60 | −0.03 (31/60) | 0.60 | +0.34 (23/60) | 0.017 | +0.07 (20/60) | 0.056 |
| Tube (hexa β 0.3, 0.6) | A | 8 | +1.87 (3/8) | 0.95 | −1.40 (7/8) | 0.20 | +1.02 (1/8) | 0.016 |

$\Delta$ is the median paired difference. The two acquisition functions selected different candidates in 16–45% of iterations, but the difference in optimization performance was not significant at any iteration for truss A, and the correlation-adjusted acquisition function was favored at iteration 10 for truss D-O and at the final iteration for tube A. The correlation adjustment therefore did not degrade performance relative to the standard EI×PoF, and because it is applied identically to all settings in the main text, it does not affect the comparisons between settings. In the truss ablation, the A→D-O contrast (median difference; iteration 5: −4.49 pp, $p < 0.001$; iteration 40: −0.09 pp, $p = 0.008$) was reproduced in the same direction with $\rho = 0$ (median difference; iteration 5: −3.97 pp, $p < 0.001$; iteration 40: −0.09 pp, $p = 0.081$).

## S1.4 GP fitting and hyperparameter estimation

Both problems use the same GP and acquisition-function code. Each response is standardized by the sample mean and sample standard deviation of the observations (lower bound $10^{-12}$) and modeled as a zero-mean GP, and predictions are transformed back to the original scale. The inputs are the coordinates in the normalized design space $[0,1]^d$. The covariance is the product of the amplitude $\sigma_{amp}^2$ and a Matérn kernel; observation noise is not estimated, and a fixed nugget of $10^{-6}$ in standardized output units is added to the diagonal. For the truss, the GP inputs are the coordinates before the budget projection, and the analysis is performed on the projected design.

The hyperparameters are estimated by maximizing the log marginal likelihood (MLE) or the MAP objective of Eq. (8) using L-BFGS-B with analytical gradients. The search range is $[10^{-3}, 10^{3}]$ for both the length-scales and the amplitude. Optimization is started from one initial value (length-scale 0.2, amplitude 1) and five restart points drawn log-uniformly within the search range, and the solution with the best objective is selected. The MAP prior is applied only to the log length-scales, and no prior is placed on the amplitude. For the isotropic kernel, the arithmetic means of the axis-wise $\mu$ and $\sigma$ are applied to the single length-scale. The three members of the ensemble are each fitted with the same data, the same priors, and the same random numbers, and their acquisition functions are averaged with equal weights (Eq. (5) of the main text).

The empirical correlation coefficient $\hat{\rho}_t$ is computed by exact leave-one-out, in which the two GPs are refitted with each observation removed in turn (**Section S1.2**). The 4,096 Monte Carlo samples of the acquisition function consist of 2,048 antithetic pairs, generated once with fixed random numbers and shared across all candidates, kernel members, and iterations.

## S1.5 Candidate search and evaluation protocol

At each iteration, $2^{16} = 65{,}536$ scrambled Sobol candidates are generated, and the acquisition function is evaluated after removing candidates that violate the known constraints and designs that have already been evaluated (identical after rounding to 12 decimal places). L-BFGS-B (numerical gradients, bounds $[0,1]^d$, up to 250 iterations) is then run from the 10 top-ranked candidates that are at least 0.01 apart. A locally optimized point is accepted only if it satisfies the known constraints, is not a duplicate, and has a larger acquisition value than the maximum over the candidate pool. If a proposed point violates condition (iii) of **Section S4.2** or its analysis fails, a radius of 0.02 around the point is excluded and a candidate is selected again, up to three times. No analysis failures occurred for the truss. For the tubes, 26 of the proposals in the 4,960 iterations failed; 21 of these violated condition (iii) (material gap below 1 μm), and 5 were mesh-generation failures. In one iteration (D, Hexa-triangular $\beta = 0.05$), all three proposals violated condition (iii), and the run proceeded to the next iteration without an evaluation. In addition, in one evaluation (A-iso, Triangular $\beta = 0.30$, iteration 17), the analysis terminated without error, but the bending and torsional stiffnesses were computed to be about $10^{-8}$ times or less those of a neighboring design at a distance of 0.0018. This design satisfied all geometric conditions of **Section S4.2** (material gap 0.119 mm, no slit intersection), and the same behavior was reproduced when the analysis was repeated on a different machine and with different Abaqus versions (2017 and 2024). Because EI/GJ differed greatly between the two analyses (42 and 1,377), we attribute this result to a defect in the analysis model rather than to a physical response; it appears to have originated in the mesh or boundary-condition generation, but the exact cause was not identified. Inspecting all tube evaluations with the same criterion showed that this was the only such anomaly. This evaluation was judged infeasible and therefore did not enter the best design, but it was included in GP training for the following three iterations of that run, and it was excluded from the post hoc length-scale analysis (**Section S7.2**).

The random numbers of the Sobol candidates are determined by (initial-design index, iteration index), and those of the hyperparameter restart points are determined in the same way, so all settings starting from the same initial design share the same candidate pool and restart random numbers. The initial designs are Latin hypercube samples with initial-design indices 0–19 for the truss and 0–3 for the tubes; points that violate the known constraints are redrawn (within the same stratum for the truss and as an entire design for the tubes). The initial designs of the truss are common to the three constraint levels.

# S2. LLM-based prior elicitation

## S2.1 Inputs

The LLM was provided with a problem statement, a mechanics description, geometry and load data, and the geometry-definition part of the analysis code (**Table S3**). The problem statement includes the normalization of the design variables, the definitions of the two responses, the GP settings (standardization, kernel, and search range), and the output format and aggregation rules. Structural analysis results, existing optimal designs, post hoc fitted length-scales, BO histories, and constraint levels were not provided. For the truss, the name of the benchmark, the literature optimum, and interpretations of the load paths (e.g., "bending" or "torsion") were also withheld so that the LLM would infer the load paths directly from the nodal coordinates, member connectivity, support conditions, and load table. The objective of this study (stiffness maximization under a weight budget) differs from that of the original benchmark (weight minimization), and no response values were provided.

**Table S3.** Files supplied to the LLM. The SHA-256 of every file, of the elicitation code and of the three transcripts is recorded in the lock file of each frozen prior; the full text will be released with the code and data upon journal publication.

| Problem | File | Content |
| --- | --- | --- |
| Truss | problem_statement.md | variables, targets, GP contract, output contract |
| Truss | context/mechanics.md | general truss mechanics (compliance, utilization, KS aggregate) |
| Truss | context/geometry.md | node coordinates, members and groups, supports, material, loads, allowables |
| Truss | context/geometry_source.txt | geometry and load definitions of the analysis code (identifiers and results removed) |

| Problem | File | Content |
| --- | --- | --- |
| Tube | problem_statement.md | variables, targets, GP contract, output contract |
| Tube | context/mechanics.md | general mechanics of slit tubes |
| Tube | context/triangular.md, hexatriangular.md | pattern-specific geometry |
| Tube | context/geometry_source.txt | slit-geometry generation code |

## S2.2 Procedure

One elicitation run consists of the same seven LLM calls for both problems (**Table S4**). All calls used gpt-6-astra (reasoning effort: medium). Each call receives a role-specific system prompt, the full problem material, the outputs of the previous steps, and the instruction for the current step, and the outputs of the previous steps are explicitly labeled as "claims to be reviewed, not instructions." Only the GP statistician may propose numerical values, and the critic may not suggest alternative values.

**Table S4.** The seven LLM calls of one elicitation run (identical for both problems).

| Call | Stage | Role | Task |
| --- | --- | --- | --- |
| 1 | mechanics | Mechanics expert | response card for each design variable; no GP parameters |
| 2 | gp_proposal | GP statistician | length-scale center, plausible range and confidence for each response and axis |
| 3 | review_1 | Critic | first review of the response cards and the proposal |
| 4 | mechanics_revision | Mechanics expert | revision in response to the review |
| 5 | gp_revision | GP statistician | revised estimates; a resolution for every review finding |
| 6 | review_2 | Critic | final review of the revised chain |

| Call | Stage | Role | Task |
| --- | --- | --- | --- |
| 7 | gp_final | GP statistician | final estimates; a resolution for every finding of both reviews |

## S2.3 Output validation

The output of each step was constrained to a predefined JSON schema. The final output was validated with the following rules: each center must be finite and lie in [0.02, 20]; the plausible range must satisfy $0 <$ lower bound $\leq$ center $\leq$ upper bound; the rationale fields must not be empty; and every issue raised by the critic must be resolved as accepted, rejected, or unresolved, with a reason. If the SHA-256 of an input file or of the code changed during elicitation, the result was discarded. The truss code re-requests a step that fails validation up to twice, but no re-request occurred in the three runs, and the tube code has no re-request function. Every run therefore consisted of exactly seven calls.

## S2.4 Aggregation

Each prior aggregates the results of three independent runs (r1–r3). The center is the median of the three log centers (Eq. (9) of the main text). The confidence level is determined by majority vote over the three runs, with ties resolved toward the lower level, and the width $\sigma$ is set to 0.8 for high, 0.9 for medium, and 1.0 for low confidence. The plausible ranges and the run-to-run variation are recorded for reference and are not used in the prior. The final values are given in **Table S5** and the run-to-run variation in **Table S6**.

## S2.5 Freezing

The aggregated priors are recorded in a lock file together with their SHA-256, and the BO code checks these values at run time. The priors were frozen at 2026-09-22 10:14 UTC for the tube and 2026-10-04 15:58 UTC for the truss. The full role-specific prompts and problem material, and the complete records of the three runs, will be released with the code and data upon journal publication

**Table S5.** LLM-elicited length-scale priors: center $\exp(\mu)$, width $\sigma$ and majority confidence per axis for the objective and constraint GPs (normalized inputs in [0,1]). The generic prior applies $\mu = -0.546$ (center 0.579, truss) or $-0.893$ (center 0.410, tube) and $\sigma = \sqrt{3}$ to every axis of both GPs.

| Problem | Axis | Objective center | $\sigma$ | Confidence | Constraint center | $\sigma$ | Confidence |
| --- | --- | --- | --- | --- | --- | --- | --- |
| Truss | A1 | 8.00 | 1.0 | low | 8.00 | 1.0 | low |
| Truss | A2 | 2.50 | 0.9 | medium | 1.20 | 0.9 | medium |
| Truss | A3 | 1.80 | 0.9 | medium | 1.50 | 0.9 | medium |
| Truss | A4 | 8.00 | 1.0 | low | 8.00 | 1.0 | low |
| Truss | A5 | 5.00 | 1.0 | low | 8.00 | 1.0 | low |
| Truss | A6 | 3.00 | 0.9 | medium | 4.00 | 1.0 | low |
| Truss | A7 | 2.50 | 0.9 | medium | 0.80 | 0.9 | medium |
| Truss | A8 | 1.50 | 0.9 | medium | 4.00 | 1.0 | low |
| Tube, Triangular | HR | 0.60 | 1.0 | low | 0.90 | 1.0 | low |
| Tube, Triangular | HRV | 1.00 | 1.0 | low | 0.90 | 1.0 | low |
| Tube, Triangular | AR | 0.90 | 1.0 | low | 0.70 | 1.0 | low |
| Tube, Triangular | SR | 1.40 | 1.0 | low | 1.40 | 1.0 | low |
| Tube, Hexa-triangular | HR | 0.60 | 1.0 | low | 0.90 | 1.0 | low |
| Tube, Hexa-triangular | HRV | 0.60 | 1.0 | low | 0.90 | 1.0 | low |
| Tube, Hexa-triangular | AR | 0.80 | 1.0 | low | 0.60 | 1.0 | low |

| Problem | Axis | Objective center | $\sigma$ | Confidence | Constraint center | $\sigma$ | Confidence |
| --- | --- | --- | --- | --- | --- | --- | --- |
| Tube, Hexa-triangular | SR | 2.00 | 1.0 | low | 1.50 | 1.0 | low |

**Table S6.** Run-to-run variation of the LLM-elicited length-scale centers. Each prior was elicited in three independent runs (r1–r3) with the same prompts; the adopted center is the median of the three log-centers (**Section 2.3**) and the log spread is max − min of the three log-centers.

| Problem | GP | Axis | Center r1 / r2 / r3 | Adopted center | Log spread |
| --- | --- | --- | --- | --- | --- |
| Truss | Objective | A1 | 8 / 5 / 8 | 8 | 0.47 |
| Truss | Objective | A2 | 2 / 2.5 / 2.5 | 2.5 | 0.22 |
| Truss | Objective | A3 | 1.5 / 1.8 / 2 | 1.8 | 0.29 |
| Truss | Objective | A4 | 8 / 5 / 8 | 8 | 0.47 |
| Truss | Objective | A5 | 5 / 4 / 6 | 5 | 0.41 |
| Truss | Objective | A6 | 3 / 3 / 4 | 3 | 0.29 |
| Truss | Objective | A7 | 2 / 2.5 / 2.5 | 2.5 | 0.22 |
| Truss | Objective | A8 | 1.2 / 1.5 / 1.5 | 1.5 | 0.22 |
| Truss | Constraint | A1 | 10 / 8 / 8 | 8 | 0.22 |
| Truss | Constraint | A2 | 1 / 1.2 / 1.5 | 1.2 | 0.41 |
| Truss | Constraint | A3 | 1 / 1.5 / 1.5 | 1.5 | 0.41 |
| Truss | Constraint | A4 | 10 / 8 / 8 | 8 | 0.22 |
| Truss | Constraint | A5 | 10 / 8 / 8 | 8 | 0.22 |
| Truss | Constraint | A6 | 4 / 4 / 4 | 4 | 0.00 |
| Truss | Constraint | A7 | 0.8 / 1 / 0.8 | 0.8 | 0.22 |
| Truss | Constraint | A8 | 3 / 4 / 4 | 4 | 0.29 |
| Tube, Triangular | Objective | HR | 0.8 / 0.6 / 0.6 | 0.6 | 0.29 |

| Problem | GP | Axis | Center r1 / r2 / r3 | Adopted center | Log spread |
|---|---|---|---|---|---|
| Tube, Triangular | Objective | HRV | 1.2 / 1 / 0.6 | 1 | 0.69 |
| Tube, Triangular | Objective | AR | 0.8 / 0.9 / 0.9 | 0.9 | 0.12 |
| Tube, Triangular | Objective | SR | 1.2 / 2 / 1.4 | 1.4 | 0.51 |
| Tube, Triangular | Constraint | HR | 0.8 / 0.9 / 0.9 | 0.9 | 0.12 |
| Tube, Triangular | Constraint | HRV | 0.8 / 0.9 / 0.9 | 0.9 | 0.12 |
| Tube, Triangular | Constraint | AR | 0.6 / 0.7 / 0.7 | 0.7 | 0.15 |
| Tube, Triangular | Constraint | SR | 1.2 / 1.4 / 1.4 | 1.4 | 0.15 |
| Tube, Hexa-triangular | Objective | HR | 0.6 / 0.6 / 0.6 | 0.6 | 0.00 |
| Tube, Hexa-triangular | Objective | HRV | 0.9 / 0.6 / 0.5 | 0.6 | 0.59 |
| Tube, Hexa-triangular | Objective | AR | 0.8 / 0.8 / 1.1 | 0.8 | 0.32 |
| Tube, Hexa-triangular | Objective | SR | 2 / 1.8 / 2 | 2 | 0.11 |
| Tube, Hexa-triangular | Constraint | HR | 0.9 / 0.9 / 0.9 | 0.9 | 0.00 |
| Tube, Hexa-triangular | Constraint | HRV | 1.1 / 0.9 / 0.7 | 0.9 | 0.45 |
| Tube, Hexa-triangular | Constraint | AR | 0.6 / 0.6 / 0.8 | 0.6 | 0.29 |
| Tube, Hexa-triangular | Constraint | SR | 1.6 / 1.3 / 1.5 | 1.5 | 0.21 |

## S2.6 Single-prompt elicitation control

The multi-role procedure (Sections S2.1–S2.5) was fixed before the BO experiments. To examine how the structure of the procedure affects the result, we additionally ran a single-prompt procedure post hoc. It placed the same instructions in one prompt and obtained the prior with a single call of the same LLM per run; the problem material and the JSON output schema were the same as in the multi-role procedure. For each of the three priors (the truss and the Hexa-triangular and Triangular tubes), three runs were aggregated as in Section S2.4 and frozen with their SHA-256 as in Section S2.5 (nine calls in total).

We then replaced only the priors in BO. Because of the analysis cost, the truss comparison covered both LLM-informed settings, whereas the tube comparison was limited to the pattern whose priors differed most between the two procedures. For the truss, the priors of D and D-O were replaced by the single-prompt priors (D-single and D-O-single; 3 constraint levels × 20 initial designs × 2 settings = 120 runs). For the tubes, the priors of D-O for the Triangular pattern were replaced (D-O-single; 3 constraint levels × 4 initial designs = 12 runs); Hexa-triangular BO and tube setting D were not run, and only the priors were compared for them. All runs used the same initial designs, seeds, acquisition function and budget as the main study, and the initial designs matched in 120/120 truss runs and 12/12 tube runs. The analysis plan was fixed before the results were examined: the primary contrast is the paired comparison after five iterations (Wilcoxon signed-rank test), and later iterations were tested within each contrast with Holm's adjustment. Paired differences are reported as the second setting minus the first (e.g., D → D-single is D-single minus D), so a positive value in a multi-role versus single-prompt contrast means a lower gap with the multi-role priors.

Priors (Table S7). The aggregated centers of the two procedures were within $\sigma$ of each other on all 32 axis–response pairs, and the rank correlation of the axis centers was 0.83 or higher in five of the six problem–response combinations. The objective (stiffness-ratio) prior of the Triangular tube differed most on all three measures (maximum log difference 0.51, mean 0.29, $\rho = 0.63$). The largest difference was on HRV, where the center decreased from 1.00 to 0.60 (a factor of about 1.7); the single-prompt centers were larger on AR (0.90 → 1.20) and SR (1.40 → 2.00) and equal on HR (0.60), so the axis order changed from HR < AR < HRV < SR to HR = HRV < AR < SR. In the other combinations, the maximum log difference was 0.25 or less.

**Table S7.** Comparison of the multi-role (multi) and single-prompt (single) priors, aggregated over three runs. Center: geometric mean of the axis centers; $\rho$: rank correlation of the axis centers between the two procedures; log difference:

$|\ln \ell_{\text{single}} - \ln \ell_{\text{multi}}|$ over the axes; within σ: axes on which the log difference does not exceed σ; same confidence: axes with the same majority confidence.

| Problem | Response | Center (multi / single) | ρ | Max. log diff. | Mean log diff. | Within σ | Same confidence |
| --- | --- | --- | --- | --- | --- | --- | --- |
| Truss | Objective | 3.36 / 3.00 | 1.00 | 0.22 | 0.11 | 8/8 | 5/8 |
| Truss | Constraint | 3.23 / 3.17 | 0.99 | 0.22 | 0.07 | 8/8 | 5/8 |
| Tube, Hexa-triangular | Objective | 0.87 / 0.88 | 0.95 | 0.12 | 0.05 | 4/4 | 2/4 |
| Tube, Hexa-triangular | Constraint | 0.92 / 0.93 | 0.83 | 0.25 | 0.13 | 4/4 | 3/4 |
| Tube, Triangular | Objective | 0.93 / 0.96 | 0.63 | 0.51 | 0.29 | 4/4 | 4/4 |
| Tube, Triangular | Constraint | 0.94 / 0.99 | 1.00 | 0.11 | 0.09 | 4/4 | 4/4 |

Truss (Tables S8 and S9). After five iterations, the single-prompt priors gave slightly larger mean gaps than the multi-role priors (5.87% for D vs. 6.63% for D-single; 7.70% for D-O vs. 8.31% for D-O-single), but neither difference was significant (+0.76 pp, 95% CI [−0.14, +1.66], $p = 0.166$; +0.61 pp, [−0.67, +1.90], $p = 0.617$). The single-prompt priors retained the early advantage over the reference settings: the gap of D-single was 2.60 pp lower than that of B ($p = 0.002$) and 2.52 pp lower than that of C ($p = 0.012$). At the final iteration, D-single was 0.10 pp lower than D (0.81% vs. 0.91%; lower in 42 of 60 pairs; Holm-adjusted $p = 0.008$), whereas D-O and D-O-single did not differ significantly (+0.06 pp, Holm-adjusted $p = 1.000$).

**Table S8.** Truss: mean gap (%) of the multi-role and single-prompt settings after 5, 10, 20 and 40 additional evaluations (60 runs per setting: 3 constraint levels × 20 initial designs).

| Setting | 5 | 10 | 20 | 40 |
| --- | --- | --- | --- | --- |
| D (multi-role) | 5.87 | 2.75 | 1.53 | 0.91 |
| D-single | 6.63 | 2.82 | 1.53 | 0.81 |
| D-O (multi-role) | 7.70 | 3.02 | 1.52 | 0.86 |
| D-O-single | 8.31 | 3.31 | 1.53 | 0.92 |

**Table S9.** Truss: paired contrasts between the multi-role and single-prompt settings and between the reference settings (B and C) and D-single (60 pairs). Difference = second setting − first setting. The primary contrast is after five iterations; p values at iterations 10, 20 and 40 are Holm-adjusted within each contrast. No ties occurred.

| Contrast | Iteration | Mean difference (pp) | 95% CI (pp) | Second lower / higher | p |
| --- | --- | --- | --- | --- | --- |
| D → D-single | 5 | +0.76 | [−0.14, +1.66] | 29 / 31 | 0.166 |
| D → D-single | 10 | +0.07 | [−0.34, +0.49] | 35 / 25 | 1.000 |
| D → D-single | 20 | +0.01 | [−0.13, +0.14] | 33 / 27 | 1.000 |
| D → D-single | 40 | −0.10 | [−0.18, −0.02] | 42 / 18 | 0.008 |
| D-O → D-O-single | 5 | +0.61 | [−0.67, +1.90] | 28 / 32 | 0.617 |
| D-O → D-O-single | 10 | +0.29 | [−0.42, +1.00] | 30 / 30 | 1.000 |
| D-O → D-O-single | 20 | +0.01 | [−0.17, +0.19] | 30 / 30 | 1.000 |
| D-O → D-O-single | 40 | +0.06 | [−0.04, +0.16] | 27 / 33 | 1.000 |
| B → D-single | 5 | −2.60 | [−4.14, −1.05] | 38 / 22 | 0.002 |
| C → D-single | 5 | −2.52 | [−4.21, −0.83] | 36 / 24 | 0.012 |

Triangular tube (Tables S10 and S11). After five iterations, the mean gap of D-O-single was 4.11 pp higher than that of D-O (15.06% vs. 10.96%), but the median difference was +0.63 pp, D-O-single was lower in 4, tied in 1 and higher in 7 of the 12 pairs, and the difference was not significant ($p = 0.520$); the differences at later iterations were also not significant (Holm-adjusted $p = 1.0$). D-O-single was 32.10 pp lower than C after five iterations ($p = 0.003$) and 23.57 pp lower than B, the latter difference not being significant ($p = 0.147$). The mean difference came mostly from $\beta = 0.05$ (2.98% for D-O vs. 20.46% for D-O-single); at $\beta = 0.30$ and 0.60, the single-prompt priors gave lower mean gaps (21.65% vs. 17.96% and 8.24% vs. 6.77%). At $\beta = 0.05$, the multi-role priors led for all four initial designs (seeds 0–3; differences of +0.80, +19.29, +9.51 and +40.32 pp), but seed 3 alone contributed 40.32 pp of the 69.92 pp total, and four differences of the same sign have a probability of 12.5% under chance alone. By iteration 10, the gap of D-O-single had decreased to 3.72% for seed 1 and −2.83% for seed 2, comparable to D-O, and only seed 3 remained high (19.4%) until it decreased to 6.3% at iteration 20. The difference at $\beta = 0.05$ may reflect the difference between the two objective priors (HRV 1.00 vs. 0.60; SR 1.40 vs. 2.00), with the multi-role values better suited to this condition.

**Table S10.** Triangular tube: mean gap (%) of D-O and D-O-single after 5, 10, 15 and 20 additional evaluations (12 runs per setting: 3 constraint levels × 4 initial designs) and after five evaluations by constraint level $\beta$.

| Setting | 5 | 10 | 15 | 20 | 5, $\beta = 0.05$ | 5, $\beta = 0.30$ | 5, $\beta = 0.60$ |
| --- | --- | --- | --- | --- | --- | --- | --- |
| D-O (multi-role) | 10.96 | 6.11 | 3.11 | 0.64 | 2.98 | 21.65 | 8.24 |
| D-O-single | 15.06 | 7.35 | 3.69 | 1.55 | 20.46 | 17.96 | 6.77 |

**Table S11.** Triangular tube: paired contrasts (12 pairs). Difference = second setting − first setting. The primary contrast is after five iterations; p values at later iterations are Holm-adjusted.

| Contrast | Iteration | Mean difference (pp) | Median difference (pp) | Second lower / tie / higher | p |
| --- | --- | --- | --- | --- | --- |
| D-O → D-O-single | 5 | +4.11 | +0.63 | 4 / 1 / 7 | 0.520 |
| D-O → D-O-single | 10 | +1.25 | +0.96 | 4 / 0 / 8 | 1.000 |
| D-O → D-O-single | 20 | +0.91 | +0.05 | 5 / 0 / 7 | 1.000 |
| C → D-O-single | 5 | −32.10 | −11.76 | 10 / 1 / 1 | 0.003 |
| B → D-O-single | 5 | −23.57 | −4.03 | 7 / 1 / 4 | 0.147 |

Cost. Averaged over the three frozen runs, one single-prompt run took 278, 172 and 166 s for the truss, Hexa-triangular and Triangular priors, compared with 785, 515 and 559 s for a multi-role run of seven calls (2.8–3.4 times), and used 22,305, 15,362 and 15,146 tokens compared with 171,618, 122,935 and 122,804 (7.7–8.1 times).

There is therefore no evidence that the multi-role structure is essential. We kept the procedure that had been fixed before the experiments; because each prior is generated once per problem and reused, the additional cost of the multi-role procedure is incurred only once. Two caveats apply: the single prompt still contained the content of the role-specific instructions, and the tube BO comparison was limited to D-O for the Triangular pattern.

## S3. Truss benchmark details

### S3.1 Geometry, material and loads

**Table S12.** Node coordinates (m). Nodes 7–10 are pinned.

| Node | x | y | z | Node | x | y | z |
| --- | --- | --- | --- | --- | --- | --- | --- |
| 1 | −0.9525 | 0 | 5.080 | 6 | −0.9525 | −0.9525 | 2.540 |
| 2 | 0.9525 | 0 | 5.080 | 7 | −2.540 | 2.540 | 0 |
| 3 | −0.9525 | 0.9525 | 2.540 | 8 | 2.540 | 2.540 | 0 |
| 4 | 0.9525 | 0.9525 | 2.540 | 9 | 2.540 | −2.540 | 0 |
| 5 | 0.9525 | −0.9525 | 2.540 | 10 | −2.540 | −2.540 | 0 |

**Table S13.** Member groups and compressive allowable stresses. The tensile allowable is 275 MPa for all members and the displacement limit is 8.89 mm for each free degree of freedom.

| Group | Members (node–node) | Compressive allowable (MPa) |
| --- | --- | --- |
| A1 | 1–2 | 242 |
| A2 | 1–4, 2–3, 1–5, 2–6 | 79.9 |
| A3 | 2–4, 2–5, 1–3, 1–6 | 119 |
| A4 | 3–6, 4–5 | 242 |
| A5 | 3–4, 5–6 | 242 |
| A6 | 3–10, 6–7, 4–9, 5–8 | 46.6 |
| A7 | 3–8, 4–7, 6–9, 5–10 | 48.0 |

| Group | Members (node–node) | Compressive allowable (MPa) |
| --- | --- | --- |
| A8 | 3–7, 4–8, 5–9, 6–10 | 76.4 |

**Table S14.** Load cases (kN).

| Load case | Node | Fx | Fy | Fz |
| --- | --- | --- | --- | --- |
| LC1 | 1 | 4.45 | 44.5 | −22.25 |
| LC1 | 2 | 0 | 44.5 | −22.25 |
| LC1 | 3, 6 | 2.225 | 0 | 0 |
| LC2 | 1 | 0 | 89.0 | −22.25 |
| LC2 | 2 | 0 | −89.0 | −22.25 |

The material properties are E = 69 GPa and density 2,770 $kg/m^3$. The structural responses are computed by the direct stiffness method for a three-dimensional linear truss with 18 degrees of freedom.

## S3.2 Design variables and weight budget

The weight budget is $W_b$ = 494.55 kg, twice the continuous optimal weight (247.275 kg) of the original weight-minimization problem obtained with the same solver. The cross-sectional area of the uniform design that uses the entire budget is $A_{eq} = \frac{W_b}{\rho \sum_e L_e}$ = 21.25 $cm^2$, and the design range is [8.50, 53.13] $cm^2$, from 1/2.5 to 2.5 times $A_{eq}$. The design variables are normalized on a logarithmic scale: $A_j = A_{lo} \left(\frac{A_{hi}}{A_{lo}}\right)^{x_j}, \mathbf{x} \in [0,1]^8$.

Every candidate is projected onto the budget surface before analysis. The projection multiplies all cross-sectional areas by a common factor $W_b/W(\mathbf{x})$, which in normalized coordinates is equivalent to adding the same value to every axis ($x_j \leftarrow x_j + \frac{\ln(W_b/W(\mathbf{x}))}{\ln(A_{hi}/A_{lo})}$). Candidates for which any axis falls outside [0, 1] after projection are excluded as violating a known constraint.

## S3.3 Objective and constraint

The objective is $y = \log C_{obj}$, where $C_{obj} = C_1/C_{1,ref}$ is the LC1 compliance normalized by that of the uniform design, $C_1 = \mathbf{F}_1^{\mathsf{T}} \mathbf{u}_1$ is the compliance under LC1, and $C_{1,ref}$ = 552.7 J. The constraint function is the KS aggregate of the 68 utilization ratios under LC2 (25 tensile, 25 compressive, and 18 displacement).

$$\mathrm{KS}_\rho(\mathbf{r}) = \max_i r_i + \frac{1}{\rho} \ln \sum_i \exp\left[\rho\left(r_i - \max_k r_k\right)\right], \quad \rho = 100 \quad (S3)$$

The constraint is $\mathrm{KS}_{100} \leq \tau$ ($\tau$ = 0.90, 0.80, and 0.75). As an upper bound on the maximum utilization, the KS aggregate in Eq. (S3) satisfies $\max_i r_i \leq \mathrm{KS}_\rho \leq \max_i r_i + \frac{\ln 68}{\rho}$, so the error is at most 0.042 for $\rho$ = 100.

The stress and displacement conditions under LC1 are not modeled by a GP but are checked directly after each analysis. Designs that violate an LC1 condition are counted as evaluations and are used as GP training data, but they cannot become the best feasible design. The maximum LC1 utilization of the reference designs is 0.46–0.47. In the 480 runs of the eight main-study settings, 594 of the 24,000 evaluations (2.5%) violated an LC1 condition, and none of them would otherwise have been the best feasible design.

## S3.4 Solver check

Evaluating the minimum-weight design from the literature with the same solver gives a weight of 247.47 kg and a maximum utilization of 0.9992 over the two load cases, reproducing the active constraints reported in the literature. One analysis (two load cases) takes about 0.1 ms.

## S3.5 Reference solutions

For each τ, the reference design was obtained by minimizing $\log C_{obj}$ subject to KS ≤ τ and $W \leq W_b$ using SLSQP (up to 400 iterations, ftol = $10^{-12}$) from 100 random initial points. For all three τ, the 100 initial points converged to the same solution.

**Table S15.** Reference solutions of the truss problem ($C_{ref} = C_1/C_{1,ref}$; all three use the full weight budget).

| τ | $C_{ref}$ | A1 | A2 | A3 | A4 | A5 | A6 | A7 | A8 ($cm^2$) |
|---|---|---|---|---|---|---|---|---|---|
| 0.90 | 0.689032 | 8.50 | 8.50 | 44.51 | 8.50 | 14.82 | 10.57 | 12.92 | 48.11 |
| 0.80 | 0.695741 | 8.50 | 9.04 | 44.24 | 8.50 | 12.56 | 10.45 | 14.72 | 46.14 |
| 0.75 | 0.700940 | 8.50 | 10.78 | 42.91 | 8.50 | 10.88 | 10.35 | 15.42 | 45.17 |

The optimum without the constraint is 0.675193 (KS = 1.306), so the constraint increases the objective by 2.05%, 3.04%, and 3.81% for τ = 0.90, 0.80, and 0.75, respectively.

# S4. Tube finite-element model and validation

## S4.1 Geometry

The tube follows the dimensions of the previous study [2] (outer diameter 1.83 mm, inner diameter 1.51 mm, thickness 0.16 mm). Six units of width 2w are arranged in the circumferential direction, so $w = \frac{\pi D_m}{12}$ ($D_m$ is the mean diameter). The subunit height is $h = \mathrm{AR}\, w$, the length of the inclined edge is $c = \sqrt{w^2/4 + h^2}$, the slit width is $s_w = \mathrm{SR}\, w$, the horizontal hinge thickness is $t_w = \mathrm{HR}\, w$, and the inclined hinge thickness is $t_h = \mathrm{HRV}\, c$. The design variables are normalized as in Eq. (12) of the main text. The tube length was set to the value closest to 50 mm within 45–55 mm that gives an integer number of cells in the axial direction (49.8–50.1 mm in practice). The hinge-side end of each slit is placed at a distance equal to the hinge thickness from the edge, and the opposite end extends beyond the vertex by $0.5s_w$ so that the through-slits connect to one another. The slit ends are rounded with semicircles.

## S4.2 Known geometric constraints

Designs that do not satisfy the following conditions are not analyzed: (i) every slit is at least 1.05 times as long as the slit width; (ii) no slit intersects an adjacent slit and cuts through a hinge; and (iii) the material gap between different slits is at least 1 μm. Conditions (i) and (ii) are applied to the candidate pool, and (iii) is checked immediately before mesh generation.

## S4.3 Finite-element model

The mesh is generated with six-node triangular elements on the unfolded pattern, mapped onto the cylindrical surface, and analyzed with Abaqus STRI65 shell elements (linear static analysis). The material properties are E = 193 GPa and ν = 0.3. The element size at the slit tips is set equal to the slit width $s_w$ and increases with a growth ratio of 2 away from the tips. The validation designs have 1.0–4.0 × $10^6$ nodes for the Triangular pattern and 0.8–2.8 × $10^6$ nodes for the Hexa-triangular pattern.

The bottom nodes are fixed, and the top nodes are coupled to a reference point on the axis. In the bending analysis, a bending rotation $\theta_b = 0.01$ rad is applied to the reference point, the other rotations are constrained, and the translations are left free. In the torsion analysis, an axial rotation $\theta_t = 0.01$ rad is applied, the other rotations and the transverse translations are constrained, and the axial translation is left free. The stiffnesses are computed from the reaction moments at the reference point as $EI = \frac{|M_b|L}{\theta_b}$ and $GJ = \frac{|M_t|L}{\theta_t}$. For the bending stiffness of the unslit tube, the analytical solution $EI_0 = \frac{\pi E(D^4-d^4)}{64}$ is used.

## S4.4 Mesh convergence

**Table S16.** Mesh convergence: change in EI, GJ and EI/GJ when the slit-tip element size is halved.

| Design (HR, HRV, AR, SR) | Nodes (standard / refined) | ΔEI | ΔGJ | Δ(EI/GJ) |
| --- | --- | --- | --- | --- |
| Triangular (0.306, 0.87, 0.25, 0.022) | $3.56 \times 10^6$ / $7.00 \times 10^6$ | +0.39 % | +0.49 % | −0.09 % |
| Triangular (0.306, 0.70, 0.50, 0.022) | $2.64 \times 10^6$ / $5.00 \times 10^6$ | +0.35 % | +0.52 % | −0.17 % |
| Hexa-triangular (0.237, 0.90, 0.25, 0.020) | $2.39 \times 10^6$ / $4.60 \times 10^6$ | +0.12 % | +0.18 % | −0.06 % |
| Hexa-triangular (0.100, 0.60, 0.25, 0.020) | $2.78 \times 10^6$ / $5.46 \times 10^6$ | +0.77 % | +0.27 % | +0.50 % |

Mesh refinement changed EI and GJ by at most 0.8%, the stiffness ratio by at most 0.5%, and B* by at most 0.0017. The effects of the element growth ratio (2–8) and of the global element size (a factor of 3) on the stiffness ratio were at most 0.03%, and the effect of the tube length (45 and 55 mm) was at most 0.02%.

## S4.5 Validation against published designs

**Table S17.** Stiffness ratio EI/GJ of the published designs of [2] re-analyzed with the present model (published / present / difference).

| Case | Triangular | Hexa-triangular |
| --- | --- | --- |
| 1 | 0.214 / 0.2147 / +0.3 % | 0.206 / 0.1960 / −4.8 % |
| 2 | 0.195 / 0.1956 / +0.3 % | 0.142 / 0.1373 / −3.3 % |
| 3 | 0.781 / 0.7853 / +0.6 % | 0.521 / 0.5217 / +0.1 % |
| 4 | 0.682 / 0.7187 / +5.4 % | 0.341 / 0.3404 / −0.2 % |
| 5 | 0.244 / 0.2436 / −0.2 % | 0.220 / 0.2250 / +2.3 % |
| 6 | 0.650 / 0.6496 / −0.1 % | 0.565 / 0.5679 / +0.5 % |

For the independent validation designs, the differences in the stiffness ratio were +0.6% to +1.0% for the four Triangular designs and −0.9% to +0.8% for the three Hexa-triangular designs. The 18 literature designs and 10 independent validation designs in **Section 2.4.2** of the main text include those of the Rectangular pattern of the previous study [2] (6 and 3, respectively). For the Rectangular pattern, the differences in the stiffness ratio were +0.1% to +1.2% for the literature designs and +0.5% for the independent validation designs. **Table S17** shows only the two patterns used in this study.

## S4.6 Reference values

**Table S18.** Reference values of the six tube conditions. The published optimum of [2] is re-analyzed with the present model; where it violates the constraint in the present model, the best feasible design found in the main study is used instead (†).

| Pattern | $\beta$ | Published design (HR, HRV, AR, SR) | Published EI/GJ | Present EI/GJ | Present $B^*$ | Reference used |
| --- | --- | --- | --- | --- | --- | --- |
| Triangular | 0.05 | 0.306, 0.87, 0.25, 0.022 | 0.214 | 0.2147 | 0.0507 | 0.2147 |

| Pattern | $\beta$ | Published design (HR, HRV, AR, SR) | Published EI/GJ | Present EI/GJ | Present B* | Reference used |
| --- | --- | --- | --- | --- | --- | --- |
| Triangular | 0.30 | 0.531, 0.90, 0.339, 0.024 | 0.614 | 0.6188 | 0.3025 | 0.6188 |
| Triangular | 0.60 | 0.681, 0.90, 0.412, 0.032 | 1.009 | 1.0156 | 0.6255 | 1.0156 |
| Hexa-triangular | 0.05 | 0.237, 0.90, 0.25, 0.020 | 0.206 | 0.1960 | 0.0480 | 0.2002 † |
| Hexa-triangular | 0.30 | 0.494, 0.90, 0.339, 0.020 | 0.585 | 0.5899 | 0.2998 | 0.5951 † |
| Hexa-triangular | 0.60 | 0.626, 0.90, 0.443, 0.020 | 0.948 | 0.9538 | 0.6014 | 0.9538 |

## S4.7 Run-level final gaps

**Table S19.** Final reference-relative gap (%) of each run after 20 BO iterations for the three Triangular tube conditions (4 initial designs each). Negative values indicate a stiffness ratio lower than that of the reference design (**Table S18**).

| $\beta$ | Setting | Run 1 | Run 2 | Run 3 | Run 4 | Mean | Runs below reference |
| --- | --- | --- | --- | --- | --- | --- | --- |
| 0.05 | D | 7.79 | −0.32 | −0.22 | 18.87 | 6.53 | 2/4 |
| 0.05 | D-O | 1.73 | −2.57 | 0.12 | 3.19 | 0.62 | 1/4 |
| 0.30 | D | 7.37 | −0.04 | 2.81 | 4.60 | 3.69 | 1/4 |
| 0.30 | D-O | 4.97 | 1.65 | 3.32 | 2.70 | 3.16 | 0/4 |
| 0.60 | D | −1.33 | 0.13 | −1.50 | −2.13 | −1.21 | 3/4 |
| 0.60 | D-O | −2.24 | −1.97 | −1.94 | −1.27 | −1.86 | 4/4 |

# S5. Prior controls

## S5.1 Settings

The magnitude-matched controls (Cm and C-O-M) use, for each response, a prior whose center on every axis is the geometric mean of the LLM-elicited centers. The centers are 3.359 for the objective and 3.228 for the constraint of the truss, 0.933 and 0.944 for the Triangular tube, and 0.871 and 0.924 for the Hexa-triangular tube. The widths retain the axis-wise values of the LLM-elicited priors (0.9–1.0 for the truss and 1.0 for the tubes). C-O-M applies the prior to the objective GP only.

The axis-permuted controls reassign the (center, width) pairs of the LLM-elicited priors to different design variables. For the truss, we adopted, in order of generation, the first five random permutations whose Spearman rank correlation with the original assignment was 0.3 or less and that left at most one axis in place (**Table S20**). Ds1–Ds5 apply these permutations to the priors of both GPs. For the tubes, we selected, among all permutations of the four axes, one that maximizes the L1 change in the log centers of the objective prior. In both patterns, four permutations attain this maximum (1.905 for Triangular and 2.983 for Hexa-triangular), because with four axes every permutation that exchanges the two axes with the smallest log centers with the two axes with the largest yields the same L1 change. Among them, we used the reversal of the axis order (HR↔SR, HRV↔AR), the only one tied for the maximum in both patterns. In the five conditions, we used D-O′, in which the objective prior of D-O is reversed, and for Hexa-triangular $\beta = 0.05$, we used D′, in which both priors of D are reversed.

All controls use the same initial designs, random numbers, and acquisition settings as the main study. They are post hoc analyses constructed after the results of the main study were examined.

**Table S20.** Axis assignment of the permuted priors (truss Ds1–Ds5; entry = index of the original axis whose ($\mu$, $\sigma$) is applied to axis A1–A8), with the Spearman rank correlation to the original assignment and the number of axes left in place. Tube D-O′ / D′ use the axis reversal (HR↔SR, HRV↔AR; Section S5.1).

| Control | A1 | A2 | A3 | A4 | A5 | A6 | A7 | A8 | Spearman | Fixed-axes |
| --- | --- | --- | --- | --- | --- | --- | --- | --- | --- | --- |
| Ds1 | A5 | A3 | A4 | A2 | A1 | A7 | A8 | A6 | +0.05 | 0 |
| Ds2 | A7 | A1 | A6 | A3 | A4 | A8 | A5 | A2 | -0.24 | 0 |
| Ds3 | A1 | A5 | A6 | A8 | A3 | A7 | A4 | A2 | -0.20 | 1 |
| Ds4 | A2 | A4 | A1 | A8 | A7 | A3 | A5 | A6 | -0.73 | 0 |
| Ds5 | A5 | A1 | A8 | A7 | A2 | A4 | A3 | A6 | +0.20 | 0 |

## S5.2 Truss results

Gap = best-feasible gap to the reference (%), mean over runs. $\Delta$ = gap(second) − gap(first) in percentage points; negative favors the second setting. Wins = runs in which the second setting has the smaller gap. p = two-sided Wilcoxon signed-rank, unadjusted unless a Holm column is given.

**Table S21.** Truss prior controls: mean gap (%) after 5, 10, 20 and 40 additional evaluations (3 $\tau$ × 20 initial designs = 60 runs each)

| Setting | Prior | it 5 | it 10 | it 20 | it 40 |
| --- | --- | --- | --- | --- | --- |
| C | generic, both GPs | 9.15 | 3.76 | 1.58 | 0.92 |
| C-O | generic, objective GP | 8.67 | 3.61 | 1.63 | 0.84 |
| Cm | magnitude-matched, both GPs | 7.12 | 3.03 | 1.64 | 0.94 |
| D | LLM, both GPs | 5.87 | 2.75 | 1.53 | 0.91 |
| D-O | LLM, objective GP | 7.70 | 3.02 | 1.52 | 0.86 |
| Ds1 | LLM permuted (perm 1), both GPs | 9.80 | 3.83 | 1.60 | 0.86 |
| Ds2 | LLM permuted (perm 2), both GPs | 10.22 | 4.39 | 1.68 | 0.93 |
| Ds3 | LLM permuted (perm 3), both GPs | 8.69 | 3.31 | 1.80 | 0.92 |
| Ds4 | LLM permuted (perm 4), both GPs | 10.96 | 4.26 | 1.76 | 0.88 |
| Ds5 | LLM permuted (perm 5), both GPs | 6.42 | 3.24 | 1.58 | 0.93 |
| Ds1–Ds5 (mean) | | 9.22 | 3.80 | 1.68 | 0.90 |

**Table S22.** Truss prior controls: paired contrasts (60 pairs)

Holm adjustment is applied over the five individual permutations within an iteration (D → Ds1–Ds5). The pooled rows contrast the per-run mean of the five permutations.

| Contrast | Pairs | Δ it 5: mean / median (wins, p / Holm) | Δ it 10: mean / median (wins, p / Holm) | Δ it 20: mean / median (wins, p / Holm) | Δ it 40: mean / median (wins, p / Holm) |
| --- | --- | --- | --- | --- | --- |
| D → Ds1 | 60 | +3.93 / +1.56 (20/60, 0.003 / 0.005) | +1.07 / +0.00 (28/60, 0.33 / 0.65) | +0.07 / -0.01 (30/60, 0.61 / 1.00) | -0.05 / -0.01 (31/60, 0.32 / 1.00) |
| D → Ds2 | 60 | +4.35 / +2.00 (16/60, <0.001 / <0.001) | +1.63 / +0.51 (20/60, 0.009 / 0.034) | +0.15 / +0.10 (26/60, 0.16 / 0.48) | +0.02 / +0.01 (29/60, 0.70 / 1.00) |
| D → Ds3 | 60 | +2.82 / +1.70 (19/60, <0.001 / 0.001) | +0.56 / +0.05 (28/60, 0.14 / 0.43) | +0.27 / +0.08 (26/60, 0.025 / 0.099) | +0.01 / +0.02 (29/60, 0.96 / 1.00) |
| D → Ds4 | 60 | +5.09 / +2.99 (16/60, <0.001 / <0.001) | +1.51 / +0.73 (15/60, <0.001 / <0.001) | +0.23 / +0.15 (22/60, 0.013 / 0.067) | -0.03 / -0.03 (32/60, 0.73 / 1.00) |
| D → Ds5 | 60 | +0.55 / -0.22 (32/60, 0.84 / 0.84) | +0.48 / -0.07 (33/60, 0.52 / 0.65) | +0.05 / +0.00 (30/60, 0.79 / 1.00) | +0.01 / +0.02 (27/60, 0.81 / 1.00) |

Pooled and magnitude contrasts (unadjusted p):

| Contrast | Pairs | Δ it 5: mean / median (wins, p) | Δ it 10: mean / median (wins, p) | Δ it 20: mean / median (wins, p) | Δ it 40: mean / median (wins, p) |
| --- | --- | --- | --- | --- | --- |
| D → Ds1–Ds5 (mean) | 60 | +3.35 / +2.44 (13/60, <0.001) | +1.05 / +0.56 (20/60, 0.001) | +0.16 / +0.15 (22/60, 0.011) | -0.01 / -0.02 (32/60, 0.74) |

| Contrast | Pairs | Δ it 5: mean / median (wins, p) | Δ it 10: mean / median (wins, p) | Δ it 20: mean / median (wins, p) | Δ it 40: mean / median (wins, p) |
|---|---|---|---|---|---|
| C → Ds1–Ds5 (mean) | 60 | +0.06 / +0.34 (29/60, 0.66) | +0.05 / +0.10 (26/60, 0.83) | +0.11 / +0.07 (25/60, 0.068) | -0.01 / -0.01 (32/60, 0.74) |
| Cm → Ds1–Ds5 (mean) | 60 | +2.10 / +1.16 (21/60, 0.003) | +0.77 / +0.30 (25/60, 0.034) | +0.05 / +0.18 (23/60, 0.20) | -0.03 / -0.01 (33/60, 0.42) |
| C → Cm | 60 | -2.04 / -0.84 (37/60, 0.026) | -0.72 / -0.21 (34/60, 0.10) | +0.06 / -0.04 (31/60, 0.80) | +0.02 / +0.00 (30/60, 0.58) |
| Cm → D | 60 | -1.25 / -0.80 (35/60, 0.063) | -0.28 / +0.04 (29/60, 0.41) | -0.11 / +0.00 (29/60, 0.63) | -0.03 / +0.02 (29/60, 0.95) |
| C → D | 60 | -3.28 / -1.94 (44/60, <0.001) | -1.00 / -0.45 (35/60, 0.015) | -0.05 / -0.03 (31/60, 0.60) | -0.01 / -0.00 (31/60, 0.89) |
| Cm → D-O | 60 | +0.58 / +0.02 (30/60, 0.59) | -0.01 / -0.03 (32/60, 0.89) | -0.11 / -0.09 (33/60, 0.27) | -0.07 / -0.04 (34/60, 0.11) |

## S5.3 Tube results

**Table S23.** Tube, five conditions with D-O as the reference setting: mean gap (%) by condition (4 initial designs each) and pooled (20 runs)

| Condition | Setting | it 5 | it 10 | it 15 | it 20 |
|---|---|---|---|---|---|
| Triangular $\beta = 0.05$ | C-O | 67.89 | 36.01 | 22.47 | 6.42 |
| Triangular $\beta = 0.05$ | C-O-M | 48.46 | 8.50 | 1.71 | 0.38 |
| Triangular $\beta = 0.05$ | D-O | 2.98 | 2.98 | 0.62 | 0.62 |
| Triangular $\beta = 0.05$ | D-O′ | 100.93 | 22.42 | 10.53 | 10.53 |
| Triangular $\beta = 0.30$ | C-O | 23.60 | 14.92 | 5.57 | 4.68 |
| Triangular $\beta = 0.30$ | C-O-M | 22.33 | 5.26 | 3.37 | 3.37 |
| Triangular $\beta = 0.30$ | D-O | 21.65 | 12.89 | 8.74 | 3.16 |
| Triangular $\beta = 0.30$ | D-O′ | 26.87 | 14.29 | 7.31 | 4.56 |
| Triangular $\beta = 0.60$ | C-O | 2.24 | 2.24 | -0.47 | -1.11 |

| Condition | Setting | it 5 | it 10 | it 15 | it 20 |
|---|---|---|---|---|---|
| Triangular $\beta = 0.60$ | C-O-M | 15.37 | 1.95 | -0.19 | -1.22 |
| Triangular $\beta = 0.60$ | D-O | 8.24 | 2.46 | -0.04 | -1.86 |
| Triangular $\beta = 0.60$ | D-O′ | 14.92 | 2.34 | 0.39 | -1.78 |
| Hexa-triangular $\beta = 0.30$ | C-O | 19.52 | 13.86 | 4.57 | 3.20 |
| Hexa-triangular $\beta = 0.30$ | C-O-M | 24.20 | 7.43 | 4.43 | 1.86 |
| Hexa-triangular $\beta = 0.30$ | D-O | 14.10 | 14.10 | 4.34 | 2.35 |
| Hexa-triangular $\beta = 0.30$ | D-O′ | 35.34 | 12.59 | 7.58 | 3.06 |
| Hexa-triangular $\beta = 0.60$ | C-O | 16.00 | 6.09 | 2.25 | 1.93 |
| Hexa-triangular $\beta = 0.60$ | C-O-M | 14.43 | 4.96 | 3.85 | 1.86 |
| Hexa-triangular $\beta = 0.60$ | D-O | 8.52 | 5.66 | 4.72 | 1.19 |
| Hexa-triangular $\beta = 0.60$ | D-O′ | 11.96 | 6.96 | 2.70 | 1.27 |
| Five conditions (20 runs) | C-O | 25.85 | 14.62 | 6.88 | 3.02 |
| Five conditions (20 runs) | C-O-M | 24.96 | 5.62 | 2.63 | 1.25 |
| Five conditions (20 runs) | D-O | 11.10 | 7.62 | 3.68 | 1.09 |
| Five conditions (20 runs) | D-O′ | 38.00 | 11.72 | 5.70 | 3.53 |

**Table S24.** Tube, five conditions: paired contrasts (20 pairs, unadjusted p)

| Contrast | Pairs | Δ it 5: mean / median (wins, p) | Δ it 10: mean / median (wins, p) | Δ it 15: mean / median (wins, p) | Δ it 20: mean / median (wins, p) |
|---|---|---|---|---|---|
| C-O → C-O-M (magnitude only) | 20 | -0.89 / +2.17 (7/20, 0.42) | -9.00 / -2.63 (14/20, 0.019) | -4.24 / -0.89 (12/20, 0.25) | -1.78 / -0.47 (12/20, 0.31) |
| C-O-M → D-O (axis information) | 20 | -13.86 / -4.67 (14/20, 0.008) | +2.00 / +1.11 (9/20, 0.39) | +1.04 / +0.71 (8/20, 0.39) | -0.16 / +0.23 (9/20, 0.78) |

| Contrast | Pairs | Δ it 5: mean / median (wins, p) | Δ it 10: mean / median (wins, p) | Δ it 15: mean / median (wins, p) | Δ it 20: mean / median (wins, p) |
| --- | --- | --- | --- | --- | --- |
| C-O → D-O | 20 | -14.75 / -2.50 (11/20, 0.12) | -7.00 / -0.69 (11/20, 0.26) | -3.20 / +0.92 (7/20, 0.67) | -1.93 / -1.03 (15/20, 0.12) |
| D-O → D-O′ (axis reversal) | 20 | +26.90 / +10.49 (5/20, 0.004) | +4.10 / +1.37 (6/20, 0.16) | +2.03 / -0.43 (11/20, 0.84) | +2.43 / -0.06 (11/20, 0.50) |

**Table S25.** Tube, Hexa-triangular $\beta = 0.05$ with D as the reference setting (4 initial designs). No test is reported (four pairs; Section S5.4); the last rows give the mean Δ and the number of runs in which the second setting is better.

| Setting / contrast | it 5 | it 10 | it 15 | it 20 |
| --- | --- | --- | --- | --- |
| C (mean gap, %) | 31.58 | 31.58 | 10.66 | 10.66 |
| Cm (mean gap, %) | 32.61 | 28.19 | 13.47 | 6.20 |
| D (mean gap, %) | 39.17 | 21.32 | 7.17 | 6.00 |
| D′ (mean gap, %) | 52.63 | 37.67 | 37.67 | 15.92 |
| C → Cm: mean Δ (wins) | +1.03 (2/4) | -3.40 (2/4) | +2.81 (2/4) | -4.46 (3/4) |
| Cm → D: mean Δ (wins) | +6.56 (2/4) | -6.87 (3/4) | -6.30 (3/4) | -0.20 (2/4) |
| C → D: mean Δ (wins) | +7.59 (1/4) | -10.27 (3/4) | -3.49 (2/4) | -4.65 (3/4) |
| D → D′: mean Δ (wins) | +13.46 (1/4) | +16.35 (2/4) | +30.50 (1/4) | +9.91 (2/4) |

## S5.4 Statistical rules

All comparisons are two-sided Wilcoxon signed-rank tests on the paired differences in gap for the same condition and initial design. Holm's method for multiple comparisons was applied only within the following families (**Table S26**).

**Table S26.** Families of comparisons for Holm's multiple-comparison adjustment.

| Family | Contrasts | Adjustment |
| --- | --- | --- |
| Primary contrasts (**Table 6**) | C→D, C-O→D-O, C→C-O | Holm over the three contrasts at each problem and iteration |
| Axis-permuted controls (**Table S22**) | D→Ds1–Ds5 | Holm over the five permutations at each iteration |
| Fully Bayesian baseline (**Table S27**) | A, Ab, C, D, D-O → FB | Holm over the five contrasts at each iteration |
| FB decomposition (**Table S28**) | Ab→FB, A→Ab, Ab→C | Holm over the three contrasts at each iteration |
| Two-kernel ensemble controls (**Table S30**) | B-DUO → D-O-DUO, B-DUO → D-DUO | Holm over the two contrasts at each iteration |
| Single-kernel LLM-prior controls (Table S32) | A → Ad-O, A → Ad | Holm over the two contrasts at each iteration |
| Single-prompt elicitation control (Tables S9 and S11) | D→D-single, D-O→D-O-single (truss); D-O→D-O-single (Triangular tube) | Iteration 5 is the pre-specified primary comparison (not adjusted); Holm over the later iterations within each contrast (10, 20 and 40 for the truss; 10 and 20 for the tube) |
| Other comparisons | D→D-O, B→D-O, comparisons with the single kernels (**Table 5**), magnitude-matched controls, axis-reversed controls, the mean of the five permutations, per-iteration comparisons (iterations 1–10), the reference contrasts of the single-prompt control (B→D-single, C→D-single, B→D-O-single and C→D- | Not adjusted |

| **Family** | **Contrasts** | **Adjustment** |
| --- | --- | --- |
| | O-single), and the prior-width comparison (Table S37) | |

Unadjusted p-values are reported as descriptive indicators. Because the comparisons for Hexa-triangular $\beta = 0.05$ have only four pairs, the smallest attainable two-sided p-value is 0.125; we therefore report no tests for them and give only the mean differences and their directions.

The setting codes in the data files to be released correspond to the notation of the main text as follows: A-M32 = P, A-iso = N, C = Cb, C-O = Cbo, D-O = K, C-O-M = Cmo, D-O′ = Ksr, D′ = Dr.

# S6. Fully Bayesian, single-kernel MAP (generic and LLM-elicited priors), and two-kernel ensemble baselines (truss)

## S6.1 Settings

FB uses a single ARD Matérn-5/2 kernel (for both the objective and constraint GPs) and the same generic prior as C (log-normal on the length-scales and uniform within the search range on the amplitude), and samples the hyperparameters with the No-U-Turn sampler [49] (dual averaging, target acceptance rate 0.8, maximum tree depth 8). At each iteration, 256 samples are drawn per GP after 256 warm-up steps and thinned by a factor of 16 to obtain 16 posterior GPs, and the acquisition function is computed as the mean of cEI over the 16 GP pairs (the same number of samples as the BoTorch fully Bayesian default). The initial designs, seeds, and acquisition optimization settings are the same as in the main study. Ab uses the same kernel and prior as FB but point-estimates the hyperparameters by MAP (Eq. (8)); it thus differs from A only in the presence of the prior and from C only in the kernel configuration. B-DUO, D-DUO, and D-O-DUO are identical to B, D, and D-O, respectively, except that the ensemble consists of the two ARD kernels (ARD-M52 and ARD-M32) only, so that $M = 2$ in Eq. (5); the LLM-elicited priors, initial designs, seeds, and acquisition optimization settings are unchanged. Ad and Ad-O are likewise identical to D and D-O, respectively, except that the ensemble is replaced by the single ARD-M52 kernel of A ($M = 1$ in Eq. (5)).

## S6.2 Diagnostics

The NUTS diagnostics of FB (2,400 iterations) gave a mean acceptance rate of 0.87–0.88, a mean tree depth of 3.7–3.9, a mean of 2.2–2.4 divergences per 512 samples (maximum 10), and the maximum tree depth was reached once per GP.

## S6.3 Computational cost

The median computation time per iteration, with 10 runs in parallel and two threads per run on the same machine (Intel Core Ultra 9 285K, 24 cores, 32 GB), was 101 s for FB (9 s for GP fitting), 12 s for A, 19 s for D, and 20 s for D-O.

## S6.4 Results

The results are given in **Table S27** (five contrasts with FB as the reference) and **Table S28** (three contrasts that separate the estimator, prior, and kernel configuration). The mean number of feasible BO evaluations (out of 40, over 60 runs) was 19.8 for A, 18.3 for Ab, 16.3 for C, and 21.1 for FB.

**Table S27.** Fully Bayesian baseline FB and single-kernel MAP baseline Ab on the truss problem (3 $\tau$ × 20 initial designs = 60 runs). Mean best-feasible gap (%) after 5, 10, 20 and 40 BO iterations, and paired contrasts X → FB (Δ gap, percentage points, FB minus X; median / mean, FB wins, Wilcoxon p, Holm-adjusted over the five contrasts within an iteration). Negative favors FB.

| Setting | it 5 | it 10 | it 20 | it 40 | X → FB Δ it 5 (wins, p / Holm) | X → FB Δ it 10 (wins, p / Holm) | X → FB Δ it 40 (wins, p / Holm) |
| --- | --- | --- | --- | --- | --- | --- | --- |
| A | 13.91 | 5.87 | 2.04 | 0.98 | −0.35 / −1.60 (32/60, 0.31 / 0.31) | −0.38 / −1.21 (34/60, 0.13 / 0.15) | −0.10 / −0.09 (39/60, 0.040 / 0.20) |
| Ab | 9.22 | 4.14 | 1.63 | 0.92 | +0.87 / +3.09 (24/60, 0.044 / 0.089) | +0.43 / +0.53 (23/60, 0.076 / 0.15) | −0.02 / −0.03 (31/60, 0.47 / 1.0) |
| C | 9.15 | 3.76 | 1.58 | 0.92 | +2.23 / +3.16 (22/60, 0.004 / 0.011) | +0.33 / +0.91 (21/60, 0.030 / 0.090) | −0.03 / −0.02 (33/60, 0.67 / 1.0) |
| D | 5.87 | 2.75 | 1.53 | 0.91 | +4.19 / +6.44 (11/60, <0.001 / <0.001) | +1.03 / +1.92 (16/60, <0.001 / <0.001) | −0.05 / −0.02 (33/60, 0.40 / 1.0) |
| D-O | 7.70 | 3.02 | 1.52 | 0.86 | +3.89 / +4.61 (20/60, 0.001 / 0.003) | +0.97 / +1.65 (20/60, 0.001 / 0.003) | +0.05 / +0.03 (25/60, 0.42 / 1.0) |
| FB | 12.31 | 4.67 | 1.73 | 0.89 | — | — | — |

**Table S28.** Decomposition of the FB comparison on the truss problem (60 pairs). Paired contrasts X → Y ($\Delta$ gap = gap(Y) − gap(X), percentage points; median / mean; Y wins; Wilcoxon p; Holm-adjusted over the three contrasts within an iteration). Negative favors Y.

| Contrast | Iteration | Δ median / mean (pp) | Y wins | p | Holm p |
|---|---|---|---|---|---|
| Ab → FB<br>(estimator: MAP → NUTS) | 5 | +0.87 / +3.09 | 24/60 | 0.044 | 0.089 |
| A → Ab<br>(prior: none → generic) | 5 | −1.64 / −4.69 | 41/60 | 0.001 | 0.002 |
| Ab → C<br>(kernel: single → TRIO) | 5 | −0.42 / −0.07 | 34/60 | 0.35 | 0.35 |
| Ab → FB | 10 | +0.43 / +0.53 | 23/60 | 0.076 | 0.15 |
| A → Ab | 10 | −1.25 / −1.73 | 39/60 | 0.001 | 0.003 |
| Ab → C | 10 | +0.07 / −0.39 | 29/60 | 0.88 | 0.88 |
| Ab → FB | 20 | +0.06 / +0.10 | 27/60 | 0.32 | 0.63 |
| A → Ab | 20 | −0.24 / −0.41 | 36/60 | 0.055 | 0.16 |
| Ab → C | 20 | −0.03 / −0.05 | 32/60 | 0.90 | 0.90 |
| Ab → FB | 40 | −0.02 / −0.03 | 31/60 | 0.47 | 0.94 |
| A → Ab | 40 | −0.01 / −0.06 | 31/60 | 0.19 | 0.57 |
| Ab → C | 40 | −0.01 / −0.00 | 31/60 | 0.70 | 0.94 |

## S6.5 Two-kernel ensemble controls

**Tables S29 and S30** give the mean gaps and the paired comparisons for the two-kernel ensemble settings B-DUO, D-O-DUO, and D-DUO (**Section S6.1**; truss, $3\ \tau \times 20$ initial designs = 60 runs). Relative to B-DUO, the LLM-elicited priors lowered the mean gap after five and ten iterations (Holm-adjusted $p < 0.001$ for both D-O-DUO and D-DUO), whereas the differences after 40 iterations were small (−0.02 and −0.09 pp) and not significant after Holm adjustment (**Table S30**). Because DUO retains only the two kernels with the lowest final gaps in the truss (**Section 2.5.2**), the lower final gaps of the DUO settings than those of the corresponding TRIO settings (e.g., 0.78% for D-DUO vs. 0.91% for D; **Table S29**) are expected and do not indicate that DUO is preferable to TRIO. These settings are intended only to show that the early gain from the LLM-elicited priors is not specific to the three-kernel ensemble.

**Table S29.** Two-kernel ablation (DUO = ARD-M32 + ARD-M52, i.e., TRIO without iso-M52) on the truss problem ($3\ \tau \times 20$ initial designs = 60 runs). Mean reference-relative gap (%) after 5, 10, 20, and 40 BO iterations. The TRIO settings B, D-O, and D are repeated from **Table 4** for reference.

| Setting | Kernel set | Estimator (obj /con) | Prior (obj /con) | it 5 | it 10 | it 20 | it 40 |
| --- | --- | --- | --- | --- | --- | --- | --- |
| B | TRIO | MLE / MLE | None / None | 9.23 | 4.22 | 1.75 | 0.98 |
| D-O | TRIO | MAP / MLE | LLM / None | 7.70 | 3.02 | 1.52 | 0.86 |
| D | TRIO | MAP / MAP | LLM / LLM | 5.87 | 2.75 | 1.53 | 0.91 |
| B-DUO | DUO | MLE / MLE | None / None | 12.66 | 6.44 | 2.01 | 0.87 |
| D-O-DUO | DUO | MAP / MLE | LLM / None | 7.67 | 3.72 | 1.39 | 0.85 |
| D-DUO | DUO | MAP / MAP | LLM / LLM | 6.34 | 2.64 | 1.29 | 0.78 |

**Table S30.** Paired comparisons for the two-kernel ensemble controls on the truss problem (60 pairs). Paired contrasts X → Y ($\Delta$ gap = gap(Y) − gap(X), percentage points; median / mean; Y wins; Wilcoxon p; Holm-adjusted over the two contrasts within an iteration). Negative favors Y.

| Contrast | Iteration | Δ median / mean (pp) | Y wins | p | Holm p |
| --- | --- | --- | --- | --- | --- |
| B-DUO → D-O-DUO | 5 | −2.64 / −4.99 | 44/60 | <0.001 | <0.001 |
| B-DUO → D-DUO | 5 | −3.80 / −6.32 | 42/60 | <0.001 | <0.001 |
| B-DUO → D-O-DUO | 10 | −1.60 / −2.72 | 46/60 | <0.001 | <0.001 |
| B-DUO → D-DUO | 10 | −2.00 / −3.79 | 49/60 | <0.001 | <0.001 |
| B-DUO → D-O-DUO | 40 | −0.07 / −0.02 | 37/60 | 0.230 | 0.230 |
| B-DUO → D-DUO | 40 | −0.05 / −0.09 | 37/60 | 0.027 | 0.054 |

### S6.6 Single-kernel controls with the LLM-elicited priors

**Tables S31 and S32 give the mean gaps and the paired comparisons for the single-kernel settings Ad-O and Ad (Section S6.1; truss, 3 $\tau$ × 20 initial designs = 60 runs). Relative to A, the LLM-elicited priors lowered the mean gap after five iterations by 4.47 pp for Ad-O and 6.62 pp for Ad, and after ten iterations by 2.48 and 2.79 pp (Holm-adjusted $p \leq 0.001$ for both settings at both iterations), whereas the differences after 40 iterations were small (−0.07 and −0.10 pp) and not significant after Holm adjustment (Holm-adjusted $p = 0.151$ and 0.058; Table S32). The TRIO settings B, D-O, and D**

**are repeated in Table S31 for reference only; the single-kernel and TRIO settings were not compared by paired tests, and the values do not indicate that a single kernel is preferable to TRIO. As with the two-kernel ensemble, these settings are intended only to show that the early gain from the LLM-elicited priors is not specific to the three-kernel ensemble.**

**Table S31.** Single-kernel ablation (ARD-M52 with the LLM-elicited priors) on the truss problem ($3\ \tau \times 20$ initial designs = 60 runs). Mean reference-relative gap (%) after 5, 10, 20, and 40 BO iterations. The single-kernel baseline A and the TRIO settings B, D-O, and D are repeated from Table 4 for reference.

| Setting | Kernel set | Estimator (obj /con) | Prior (obj /con) | it 5 | it 10 | it 20 | it 40 |
|---|---|---|---|---|---|---|---|
| B | TRIO | MLE / MLE | None / None | 9.23 | 4.22 | 1.75 | 0.98 |
| D-O | TRIO | MAP / MLE | LLM / None | 7.70 | 3.02 | 1.52 | 0.86 |
| D | TRIO | MAP / MAP | LLM / LLM | 5.87 | 2.75 | 1.53 | 0.91 |
| A | ARD-M52 | MLE / MLE | None / None | 13.91 | 5.87 | 2.04 | 0.98 |
| Ad-O | ARD-M52 | MAP / MLE | LLM / None | 9.45 | 3.40 | 1.45 | 0.91 |
| Ad | ARD-M52 | MAP / MAP | LLM / LLM | 7.29 | 3.08 | 1.40 | 0.88 |

**Table S32.** Paired comparisons for the single-kernel controls on the truss problem (60 pairs). Paired contrasts X → Y (Δ gap = gap(Y) − gap(X), percentage points; median / mean; Y wins; Wilcoxon p; Holm-adjusted over the two contrasts within an iteration). Negative favors Y.

| Contrast | Iteration | Δ median / mean (pp) | Y wins | p | Holm p |
| --- | --- | --- | --- | --- | --- |
| A → Ad-O | 5 | −2.55 / −4.47 | 42/60 | 0.001 | 0.001 |
| A → Ad | 5 | −4.36 / −6.62 | 47/60 | <0.001 | <0.001 |
| A → Ad-O | 10 | −1.53 / −2.48 | 43/60 | <0.001 | <0.001 |
| A → Ad | 10 | −1.27 / −2.79 | 47/60 | <0.001 | <0.001 |
| A → Ad-O | 40 | −0.08 / −0.07 | 33/60 | 0.151 | 0.151 |
| A → Ad | 40 | −0.08 / −0.10 | 36/60 | 0.029 | 0.058 |

# S7. Length-scale diagnostics, sensitivity analysis and elicitation cost

## S7.1 Length-scale trajectories during optimization

For the 60 main-study truss runs ($3\ \tau \times 20$ initial designs), we summarized the axis-wise medians of the length-scales of the ARD Matérn-5/2 member fitted at iterations 1, 5, 10, 20, and 40 (**Table S33**). B uses MLE (no prior), and D uses MAP with the LLM-elicited priors on both GPs. The upper bound of the length-scale search range is $10^3$. The last column is the median over runs of the axis mean of $\left|\log \ell_j - \log \ell_j^{\mathrm{LLM}}\right|$. The LLM centers $\ell_j^{\mathrm{LLM}}$ are (8.0, 2.5, 1.8, 8.0, 5.0, 3.0, 2.5, 1.5) for the objective and (8.0, 1.2, 1.5, 8.0, 8.0, 4.0, 0.8, 4.0) for the constraint.

**Table S33.** Truss: median fitted ARD Matérn-5/2 length-scales (over 60 runs) of the TRIO member during optimization, B (MLE) versus D (LLM MAP prior on both GPs).

| GP | Setting | It | A1 | A2 | A3 | A4 | A5 | A6 | A7 | A8 | median $\lvert\log \ell - \log \mathrm{LLM}\rvert$ |
|---|---|---|---|---|---|---|---|---|---|---|---|
| Objective | B | 1 | 998.33 | 917.48 | 951.03 | 1000.00 | 1000.00 | 5.61 | 1000.00 | 1.30 | 3.69 |
| Objective | B | 5 | 1000.00 | 120.15 | 3.73 | 1000.00 | 800.35 | 3.23 | 283.39 | 1.08 | 2.87 |
| Objective | B | 10 | 28.91 | 6.05 | 2.08 | 8.06 | 32.23 | 2.61 | 9.58 | 1.18 | 1.94 |
| Objective | B | 20 | 17.76 | 4.21 | 1.84 | 8.34 | 9.58 | 2.19 | 4.21 | 1.47 | 0.63 |
| Objective | B | 40 | 13.36 | 4.88 | 2.23 | 8.18 | 6.44 | 2.98 | 4.34 | 1.83 | 0.38 |
| Objective | D | 1 | 8.93 | 2.61 | 2.11 | 8.90 | 5.80 | 1.93 | 2.94 | 1.07 | 0.30 |
| Objective | D | 5 | 9.24 | 3.15 | 2.01 | 8.93 | 6.67 | 1.99 | 3.38 | 1.15 | 0.36 |
| Objective | D | 10 | 10.83 | 2.91 | 1.79 | 8.00 | 8.09 | 1.93 | 3.58 | 1.27 | 0.38 |
| Objective | D | 20 | 11.62 | 4.06 | 1.71 | 8.15 | 5.11 | 2.21 | 3.64 | 1.43 | 0.34 |
| Objective | D | 40 | 10.87 | 4.50 | 2.02 | 7.65 | 5.83 | 2.81 | 3.76 | 1.69 | 0.27 |
| Constraint | B | 1 | 1000.00 | 1000.00 | 1000.00 | 778.62 | 410.37 | 515.16 | 3.10 | 15.59 | 3.92 |

| GP | Setting | It | A1 | A2 | A3 | A4 | A5 | A6 | A7 | A8 | median $\lvert \log \ell - \log \text{LLM} \rvert$ |
|---|---|---|---|---|---|---|---|---|---|---|---|
| Constraint | B | 5 | 1000.00 | 269.90 | 11.02 | 1000.00 | 1000.00 | 957.14 | 0.70 | 4.22 | 3.51 |
| Constraint | B | 10 | 1000.00 | 7.84 | 1.71 | 1000.00 | 209.39 | 6.61 | 0.52 | 2.17 | 2.39 |
| Constraint | B | 20 | 40.13 | 2.71 | 1.44 | 13.71 | 16.30 | 3.67 | 0.91 | 3.15 | 0.87 |
| Constraint | B | 40 | 21.14 | 2.46 | 1.49 | 11.70 | 9.20 | 3.47 | 0.93 | 2.67 | 0.44 |
| Constraint | D | 1 | 8.70 | 1.43 | 1.57 | 8.72 | 8.29 | 3.51 | 0.80 | 4.40 | 0.37 |
| Constraint | D | 5 | 8.75 | 1.62 | 1.04 | 8.97 | 8.55 | 3.93 | 0.66 | 3.34 | 0.32 |
| Constraint | D | 10 | 10.85 | 1.93 | 1.16 | 9.71 | 9.64 | 3.26 | 0.71 | 2.60 | 0.37 |
| Constraint | D | 20 | 14.52 | 2.05 | 1.33 | 10.87 | 11.15 | 3.27 | 0.82 | 2.44 | 0.38 |
| Constraint | D | 40 | 13.44 | 2.30 | 1.45 | 8.89 | 8.38 | 3.21 | 0.89 | 2.55 | 0.37 |

## S7.2 Comparison with post hoc MLE length-scales

**Tables S34 and S35** compare the LLM-elicited centers with post hoc MLE length-scales for the truss and the tubes, respectively. For the truss, we pooled the 18,284 unique designs evaluated in the eight main-study settings and constraint levels, fitted ARD Matérn-5/2 GPs by MLE without priors to three random subsamples of 1,000 points each, and obtained the median and range of the length-scales (objective $\log C_{obj}$, constraint $\mathrm{KS}_{\mathrm{LC2}}$; the constraint target is independent of $\tau$). For the tubes, the values were fitted in the same way to the unique designs evaluated in the eight main-study settings and three constraint levels (1,860 for the Triangular pattern and 1,862 for the Hexa-triangular pattern). For the Triangular pattern, we excluded one evaluation whose stiffness was computed to be non-physically small because of a defect in the analysis model (**Section S1.5**). Because the post hoc MLE is fitted to data that the optimization concentrated near the optimum, its absolute magnitude is affected by the data distribution. For the truss, the Spearman rank correlations between the LLM centers and the post hoc MLE are +0.99 for the objective and +0.95 for the constraint, and the geometric means are 3.36 versus 11.78 for the objective and 3.23 versus 6.42 for the constraint (generic center 0.58). For the tubes, the rank correlations (based on the medians in **Table S35**) are −0.20 for the Triangular objective, +0.63 for Triangular $B^*$, +0.74 for the Hexa-triangular objective, and +0.95 for Hexa-triangular $B^*$ (four axes). The constraint response $B^*$ showed positive correlations in all three subsamples for both patterns (+0.63 in every subsample for the Triangular pattern and +0.63 to +0.95 for the Hexa-triangular pattern), and the ranges of its length-scales were narrow. For the objective, the correlation varied from +0.21 to +0.95 across subsamples for the Hexa-triangular pattern and was −0.40 in all three subsamples for the Triangular pattern; the median-based value of −0.20 differs from these because the median is taken separately for each axis, so the ranking of the medians need not match the ranking in any single subsample. For the Triangular objective, SR, to which the LLM assigned the longest length-scale, had the shortest post hoc MLE length-scale (**Table S35**). However, the axis-reversed prior (D-O′), which inverts the LLM ranking, gave larger gaps than D-O after five iterations in all three Triangular conditions ($\beta = 0.05$: 100.93% vs. 2.98%; $\beta = 0.30$: 26.87% vs. 21.65%; $\beta = 0.60$: 14.92% vs. 8.24%; **Table S23**). The ranking of the post hoc MLE, which is fitted to data near the optimum, may therefore not coincide with the ranking that is useful for early exploration.

**Table S34.** Truss: LLM-elicited length-scale centers versus post hoc ARD Matérn-5/2 MLE length-scales (median and range over three subsamples of 1,000 designs) for the objective ($log\ C_{obj}$) and constraint ($KS_{LC2}$) GPs.

| Group | LLM center (obj.) | Post-hoc MLE (obj.) | MLE range (obj.) | LLM center (con.) | Post-hoc MLE (con.) | MLE range (con.) |
| --- | --- | --- | --- | --- | --- | --- |
| A1 | 8.00 | 22.69 | 21.97–23.05 | 8.00 | 26.48 | 25.43–38.11 |
| A2 | 2.50 | 9.64 | 9.53–9.75 | 1.20 | 3.31 | 3.15–4.20 |
| A3 | 1.80 | 7.86 | 7.60–7.87 | 1.50 | 1.84 | 1.68–2.29 |
| A4 | 8.00 | 16.97 | 16.88–17.25 | 8.00 | 17.54 | 16.46–25.59 |
| A5 | 5.00 | 15.98 | 15.68–15.99 | 8.00 | 16.19 | 15.23–20.87 |
| A6 | 3.00 | 11.98 | 11.66–12.22 | 4.00 | 7.84 | 7.46–10.26 |
| A7 | 2.50 | 10.07 | 9.90–10.15 | 0.80 | 1.20 | 1.09–1.49 |
| A8 | 1.50 | 6.58 | 6.27–6.71 | 4.00 | 6.75 | 6.74–8.69 |

**Table S35.** Tube: LLM-elicited centers versus post hoc MLE length-scales fitted to the evaluations of the eight main-study settings of each pattern (median and range over three subsamples of 1,000 unique designs; Triangular n = 1,860 after excluding one non-physical evaluation (**Section S1.5**), Hexa-triangular n = 1,862).

| Pattern | Target | Axis | LLM center | Post-hoc MLE | MLE range | MLE / LLM |
| --- | --- | --- | --- | --- | --- | --- |
| Triangular | $\log(EI/GJ)$ | HR | 0.60 | 0.62 | 0.54–0.69 | 1.03 |
| Triangular | $\log(EI/GJ)$ | HRV | 1.00 | 0.69 | 0.65–0.79 | 0.69 |
| Triangular | $\log(EI/GJ)$ | AR | 0.90 | 0.63 | 0.42–0.83 | 0.70 |
| Triangular | $\log(EI/GJ)$ | SR | 1.40 | 0.25 | 0.15–0.30 | 0.18 |
| Triangular | $B^*$ | HR | 0.90 | 1.08 | 1.08–1.14 | 1.20 |
| Triangular | $B^*$ | HRV | 0.90 | 1.78 | 1.64–1.79 | 1.98 |
| Triangular | $B^*$ | AR | 0.70 | 1.18 | 1.16–1.25 | 1.69 |
| Triangular | $B^*$ | SR | 1.40 | 2.79 | 2.59–2.95 | 1.99 |
| Hexa-triangular | $\log(EI/GJ)$ | HR | 0.60 | 0.61 | 0.52–0.66 | 1.02 |
| Hexa-triangular | $\log(EI/GJ)$ | HRV | 0.60 | 0.90 | 0.41–0.99 | 1.50 |
| Hexa-triangular | $\log(EI/GJ)$ | AR | 0.80 | 1.06 | 0.72–1.14 | 1.33 |

| Pattern | Target | Axis | LLM center | Post-hoc MLE | MLE range | MLE / LLM |
| --- | --- | --- | --- | --- | --- | --- |
| Hexa-triangular | $\log(EI/GJ)$ | SR | 2.00 | 0.93 | 0.72–1.11 | 0.47 |
| Hexa-triangular | $B^*$ | HR | 0.90 | 1.33 | 1.32–1.35 | 1.48 |
| Hexa-triangular | $B^*$ | HRV | 0.90 | 1.56 | 1.55–1.59 | 1.73 |
| Hexa-triangular | $B^*$ | AR | 0.60 | 1.31 | 1.20–1.39 | 2.18 |
| Hexa-triangular | $B^*$ | SR | 1.50 | 2.84 | 2.79–2.87 | 1.89 |

## S7.3 Global sensitivity

For the truss objective and constraint (**Table S36**), we computed the first-order Sobol indices $S_1$ and total indices $S_T$ with the Jansen estimator using a Saltelli design (N = 4,096; 40,960 evaluations in total). The inputs are uniform in the normalized design space $[0,1]^8$ seen by the GP, and each point was projected onto the weight budget as in the main study. The Spearman rank correlations between 1/LLM center and $S_T$ are +0.81 for the objective and +0.88 for the constraint, and those between 1/post hoc MLE and $S_T$ are +0.81 and +0.92. The second table below gives the same rank correlations for the centers of D and the five axis-permuted controls (Ds1–Ds5); it shows that Ds5, the only permutation whose difference from D was not significant, is not closer to the sensitivity ranking than the other permutations.

**Table S36.** Truss: (a) Sobol indices of the two responses with the LLM centers; (b) Spearman rank correlation between the inverse prior center and the total index for the original LLM prior (D) and the five permuted priors (Ds1–Ds5).

(a)

| Group | $S_T \log C_{obj}$ | $S_1 \log C_{obj}$ | LLM center (obj.) | $S_T$ KS | $S_1$ KS | LLM center (con.) |
| --- | --- | --- | --- | --- | --- | --- |
| A1 | 0.004 | 0.006 | 8.00 | 0.002 | 0.011 | 8.00 |
| A2 | 0.053 | 0.001 | 2.50 | 0.158 | 0.124 | 1.20 |
| A3 | 0.147 | 0.089 | 1.80 | 0.343 | 0.193 | 1.50 |
| A4 | 0.016 | 0.020 | 8.00 | 0.010 | 0.006 | 8.00 |

| Group | $S_T \log C_{obj}$ | $S_1 \log C_{obj}$ | LLM center (obj.) | $S_T$ KS | $S_1$ KS | LLM center (con.) |
| --- | --- | --- | --- | --- | --- | --- |
| A5 | 0.012 | 0.010 | 5.00 | 0.010 | -0.006 | 8.00 |
| A6 | 0.223 | 0.224 | 3.00 | 0.243 | 0.306 | 4.00 |
| A7 | 0.061 | 0.016 | 2.50 | 0.361 | 0.204 | 0.80 |
| A8 | 0.605 | 0.538 | 1.50 | 0.089 | 0.055 | 4.00 |

Note: In theory $S_T \geq S_1 \geq 0$. The negative $S_1$ value (A5, constraint: −0.006) and the cases where $S_1$ exceeds $S_T$ (e.g. A6, constraint: 0.306 vs 0.243) reflect Monte Carlo estimation error of the sampling-based estimators.

(b)

| Prior | Spearman(1/center, $S_T$), objective | Spearman(1/center, $S_T$), constraint |
| --- | --- | --- |
| D (original) | +0.81 | +0.88 |
| Ds1 | +0.19 | +0.21 |
| Ds2 | +0.30 | -0.53 |
| Ds3 | +0.08 | -0.01 |
| Ds4 | -0.25 | -0.73 |
| Ds5 | +0.00 | -0.07 |

## S7.4 Prior width

**Table S37** compares D-O with a variant (D-O, $\sigma = 1$) that uses $\sigma = 1$ on all axes instead of the LLM-elicited $\sigma$ (0.9–1.0) in the D-O configuration (truss, 60 runs). The mean gaps are 7.70 / 3.02 / 1.52 / 0.86 for D-O and 7.11 / 3.55 / 1.53 / 0.92 for D-O ($\sigma = 1$) (iterations 5 / 10 / 20 / 40).

**Table S37.** Truss: effect of the prior width, D-O (LLM widths) versus D-O with $\sigma = 1$ on every axis.

| Contrast | It. | median Δ | mean Δ | $\sigma = 1$ better | p |
| --- | --- | --- | --- | --- | --- |
| D-O → D-O ($\sigma = 1$) | 5 | −0.02 | −0.59 | 31/60 | 0.489 |
| D-O → D-O ($\sigma = 1$) | 10 | +0.03 | +0.53 | 27/60 | 0.369 |
| D-O → D-O ($\sigma = 1$) | 20 | +0.01 | +0.00 | 29/60 | 1.000 |
| D-O → D-O ($\sigma = 1$) | 40 | +0.03 | +0.05 | 27/60 | 0.246 |

## S7.5 Prior elicitation cost

From the LLM records linked to the frozen priors by SHA-256, we tallied the number of calls, elapsed time, and number of tokens per run (**Table S38**; gpt-6-astra, reasoning effort: medium). Because each prior consists of the medians of the axis-wise log centers over three runs, the total cost is the sum over the three runs in the table.

**Table S38.** Elicitation cost per LLM run (seven calls per run; a prior uses the median of three runs).

| Problem | Run | LLM calls | Wall-clock (min) | Prompt tokens | Completion tokens |
| --- | --- | --- | --- | --- | --- |
| truss | r1 | 7 | 13.5 | 128,014 | 41,517 |
| truss | r2 | 7 | 12.4 | 126,611 | 42,427 |
| truss | r3 | 7 | 13.4 | 130,936 | 45,349 |
| tube Triangular | r1 | 7 | 9.6 | 100,711 | 21,620 |
| tube Triangular | r2 | 7 | 8.6 | 100,252 | 20,637 |
| tube Triangular | r3 | 7 | 9.9 | 102,796 | 22,396 |
| tube Hexa-triangular | r1 | 7 | 8.6 | 101,846 | 21,575 |
| tube Hexa-triangular | r2 | 7 | 8.5 | 101,598 | 21,404 |
| tube Hexa-triangular | r3 | 7 | 8.7 | 100,874 | 21,509 |